%% file: main.tex
\newif\ifquickdraft
\quickdraftfalse
\newif\ifliveplots
\liveplotsfalse
\ifquickdraft
  \PassOptionsToPackage{pdfpagelabels=false}{hyperref}
\fi
\documentclass[11pt, logo, onecolumn]{device-study}
\usepackage[authoryear, sort&compress, round]{natbib}
\usepackage{booktabs}
\usepackage[normalem]{ulem}
\usepackage{multirow}
\usepackage{array}
\usepackage{float}
\usepackage{adjustbox}
\usepackage{cleveref}
\usepackage{placeins}
\usepackage{amsmath,amssymb}
\usepackage{tikz}
\ifliveplots

\usepackage{pgfplots}
\pgfplotsset{compat=1.18}
\usetikzlibrary{arrows.meta,positioning,calc,shapes.geometric}
\fi
\newcolumntype{Y}{>{\raggedright\arraybackslash}X}
\newcolumntype{L}[1]{>{\raggedright\let\newline\\\arraybackslash\hspace{0pt}}m{#1}}
\newcolumntype{C}[1]{>{\centering\arraybackslash}m{#1}}
\newcolumntype{R}[1]{>{\raggedleft\let\newline\\\arraybackslash\hspace{0pt}}m{#1}}

\ifquickdraft
  \ifXeTeX
    \IfFileExists{bookmark.sty}{\let\enablepdfmarks\relax}{}
    \ifdefined\enablepdfmarks
    \usepackage{bookmark}
    \makeatletter
    \NewCommandCopy\writeDraftBookmark\bookmark
    \renewcommand{\bookmark}[2][]{\begingroup\@fileswtrue\writeDraftBookmark[#1]{#2}\endgroup}
    \makeatother
    \fi
  \fi
  \makeatletter
  \makeatother
\else
\fi

\title{T-Audio: An Audio Large Language Model with Enhanced Tool Use}
\shorttitle{T-Audio: An Audio Large Language Model with Enhanced Tool Use}
\reportnumber{Technical Report}
\input{authors}
\hypersetup{pdftitle={T-Audio: An Audio Large Language Model with Enhanced Tool Use},
pdfsubject={End-to-end speech-to-text model for smart-home multi-device control and household tool calling},linkcolor=MMTeal!75!black,urlcolor=MMTeal!75!black,citecolor=MMSlateDark}
\let\baseNormalsize\normalsize
\renewcommand{\normalsize}{\baseNormalsize\fontsize{10.1}{12.05}\selectfont}
\renewcommand{\small}{\fontsize{9.1}{10.5}\selectfont}
\normalsize
\renewcommand{\topfraction}{0.92}
\renewcommand{\bottomfraction}{0.85}
\renewcommand{\textfraction}{0.08}
\renewcommand{\floatpagefraction}{0.74}
\renewcommand{\absfont}{\normalfont\fontsize{10.4}{13.5}\selectfont}
\definecolor{Ink}{HTML}{193A52}
\definecolor{Sea}{HTML}{087F75}
\definecolor{Rust}{HTML}{B6462B}
\definecolor{Sky}{HTML}{496F99}
\definecolor{Pale}{HTML}{E6EFF4}
\newcommand{\chartfont}{\normalfont\fontsize{9.1}{10.5}\selectfont}
\newcommand{\chartsmall}{\normalfont\fontsize{8.5}{10}\selectfont}
\renewcommand{\arraystretch}{1.12}

\newcommand{\lead}[1]{\textbf{#1.}\enspace}

\newcommand{\noteunder}[1]{\par\smallskip{\footnotesize\raggedright #1\par}}

\author{%
  \begin{minipage}{\linewidth}\vspace*{7pt}
  \centering
  \setlength{\parskip}{0pt}%
  \normalfont\fontsize{9.5}{13.5}\selectfont\color{black}%
  Yilin Chen$^*$, Mingan Lin$^*$, Xiaoyi Wang$^*$, Kaiquan Chen$^*$, Yue Ma$^*$, Moyang Qin$^*$\par
  Jianyong Wang, Guannan Ma, Zili Huang, Jia Fu, Hailei Yan, Tianyu Qi, Wenze Zhang\par
  Zeao Tu, Fan Yang, Lu Fan, Zenan Zhou$^{\dagger}$, Xu Yang, Xiao Le, Youzheng Wu, Xiaodong He\par
  \vspace{5pt}\textbf{JD.com}\par\vspace{10pt}
  \end{minipage}%
}

\begin{abstract}
\input{sections/00_abstract}
\end{abstract}

\begin{document}
\maketitle
\color{black}
\begingroup
\renewcommand\thefootnote{}%
\footnotetext{$^*$Equal contribution.}%
\footnotetext{$^{\dagger}$Corresponding Author (\texttt{zhouzenan.1@jd.com}).}%
\endgroup

\input{figures/study}
\input{sections/01_introduction}
\FloatBarrier

\input{sections/02_text_data}
\FloatBarrier

\input{sections/03_speech_data}
\FloatBarrier


\input{sections/04_main_evaluation}
\clearpage

\input{sections/06_deployment_conclusion}

\clearpage
\renewcommand{\normalsize}{\baseNormalsize\fontsize{9.6}{11.25}\selectfont}
\renewcommand{\small}{\fontsize{9.05}{10.55}\selectfont}
\normalsize
\setlength{\parskip}{3pt}
\Urlmuskip=0mu plus 1mu\relax
\ifquickdraft

\input{draft/bibliography.tex}
\else
  \bibliography{references}
\fi

\clearpage
\appendix
\section*{\LARGE Appendix}
\input{sections/appendix_a_training}
\FloatBarrier
\input{sections/appendix_c_speech_corpus}
\FloatBarrier
\input{sections/appendix_e_s2t_metrics}
\FloatBarrier
\input{sections/05_ablations}
\FloatBarrier
\end{document}

%% file: authors.tex
\newcommand{\ReportAuthorNames}{Anonymous authors}
\author{\ReportAuthorNames}
\hypersetup{pdfauthor={\ReportAuthorNames}}

%% file: sections/00_abstract.tex
Despite recent advances in audio large language models, reliable tool use in real-world environments remains challenging. Models must understand spoken requests across diverse speakers, dialects, and acoustic conditions while adapting to different tool schemas, following context-dependent rules, and responding to execution feedback. We introduce \textbf{T-Audio}, an audio large language model that generates structured tool calls and natural language responses directly from speech and contextual information without intermediate transcription. T-Audio is fine-tuned from Qwen3-Omni-30B-A3B on 405k audio-text and text-only examples focused on Chinese-language voice interactions. Our training mixture combines open-source datasets, real-world user interactions, and synthetic examples derived from device specifications. To improve generalization, we vary tool schemas, construct paired examples in which changing a single rule alters the required action, and simulate multi-step interactions with execution feedback. Speech inputs include both original user recordings and synthesized speech across diverse acoustic conditions. On an internal benchmark of 12,062 spoken requests spanning smart homes, in-vehicle assistants, and mobile applications, T-Audio achieves \textbf{93.75\%} overall accuracy, outperforming the strongest commercial speech baseline by 5.25 percentage points, with particularly large gains on dialectal and multi-command requests. On public benchmarks, T-Audio ranks first among the evaluated open-weight models on five of 12 tool-use tasks and achieves the lowest character error rate (\textbf{4.86\%}) on noisy Chinese speech. Compared with a cascaded ASR--LLM pipeline, \emph{T-Audio} achieves similar throughput while reducing median time to first token by up to \textbf{44.6\%} and median end-to-end latency by up to \textbf{20.5\%} for concurrent tool-calling requests.

%% file: figures/study.tex
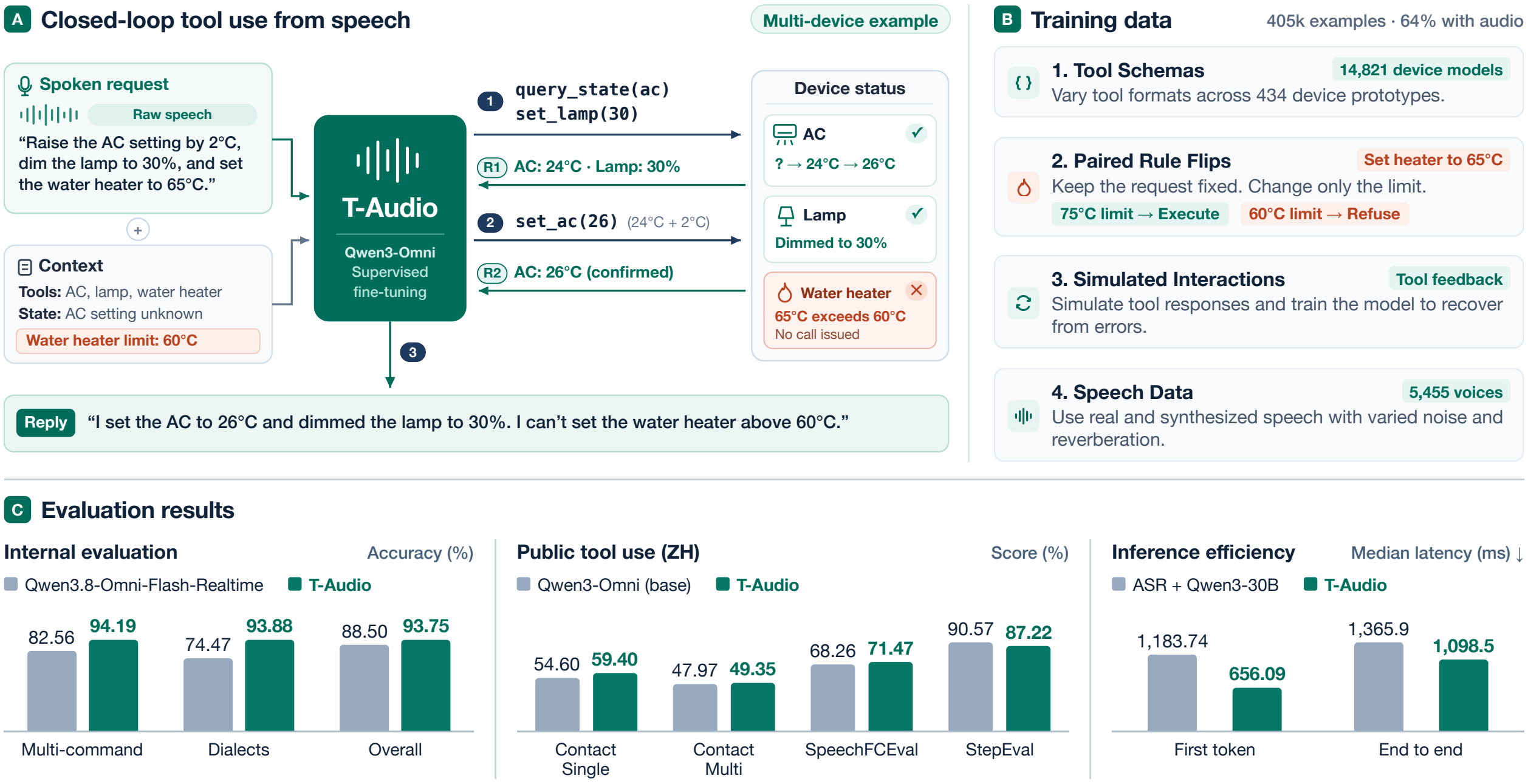
\begin{figure}[!htb]\vspace{7pt}\centering
\ifliveplots%
\begin{tikzpicture}[x=1cm,y=1cm,font=\chartfont,text=Ink,
 stage/.style={rounded corners=2.8pt,minimum height=1.54cm,inner sep=3.5pt,align=center,fill=Pale,text width=4.68cm},
 flow/.style={-{Stealth[length=1.7mm]},line width=.95pt,draw=Sky},
 heading/.style={font=\chartfont\bfseries,anchor=west}]
\foreach \x/\t in {0/{1. Multi-Source Data Engine},5.45/{2. End-to-End S2T Model},10.90/{3. Speech Evaluation}}{
 \node[heading] at (\x,4.14){\t};}
\foreach \x in {0,5.45,10.90}{
 \draw[MMBorder,thick] (\x,3.88)--++(4.80,0);}
\node[stage] (data) at (2.40,2.80){\textbf{Three text data sources}\\Open-source datasets\\Production datasets\\Synthetic data};
\node[stage,fill=MMTealLight] (model) at (7.85,2.80){\textbf{S2T-v2 (Ours)}\\Qwen3-Omni-30B-A3B\\Fine-tuned on 405k examples};
\node[stage] (eval) at (13.30,2.80){\textbf{S2T-v2 (Ours)}\\92.71\% exact spoken calls,\\89.33\% negative refusal,\\90.71\% macro classification};
\draw[flow] (data)--(model);
\draw[flow,Sea] (model)--(eval);

\node[stage,minimum height=1.18cm,fill=MMPanel,draw=MMBorder] (e1) at (2.40,0.88){API consolidation, multi-room,\\closed-loop \& refusal balance};
\node[stage,minimum height=1.18cm,fill=MMPanel,draw=MMBorder] (e2) at (7.85,0.88){Audio + home context $\rightarrow$\\Tool calls, routing, or replies};
\node[stage,minimum height=1.18cm,fill=MMPanel,draw=MMBorder] (e3) at (13.30,0.88){12,062 household tasks\\\& 78,635 core public tasks};
\draw[flow,draw=MMSlateDark,dashed] (data)--(e1);
\draw[flow,draw=MMSlateDark,dashed] (model)--(e2);
\draw[flow,draw=MMSlateDark,dashed] (eval)--(e3);
\end{tikzpicture}%
\else%
\includegraphics[width=\linewidth,trim={15bp 0bp 15bp 5bp},clip]{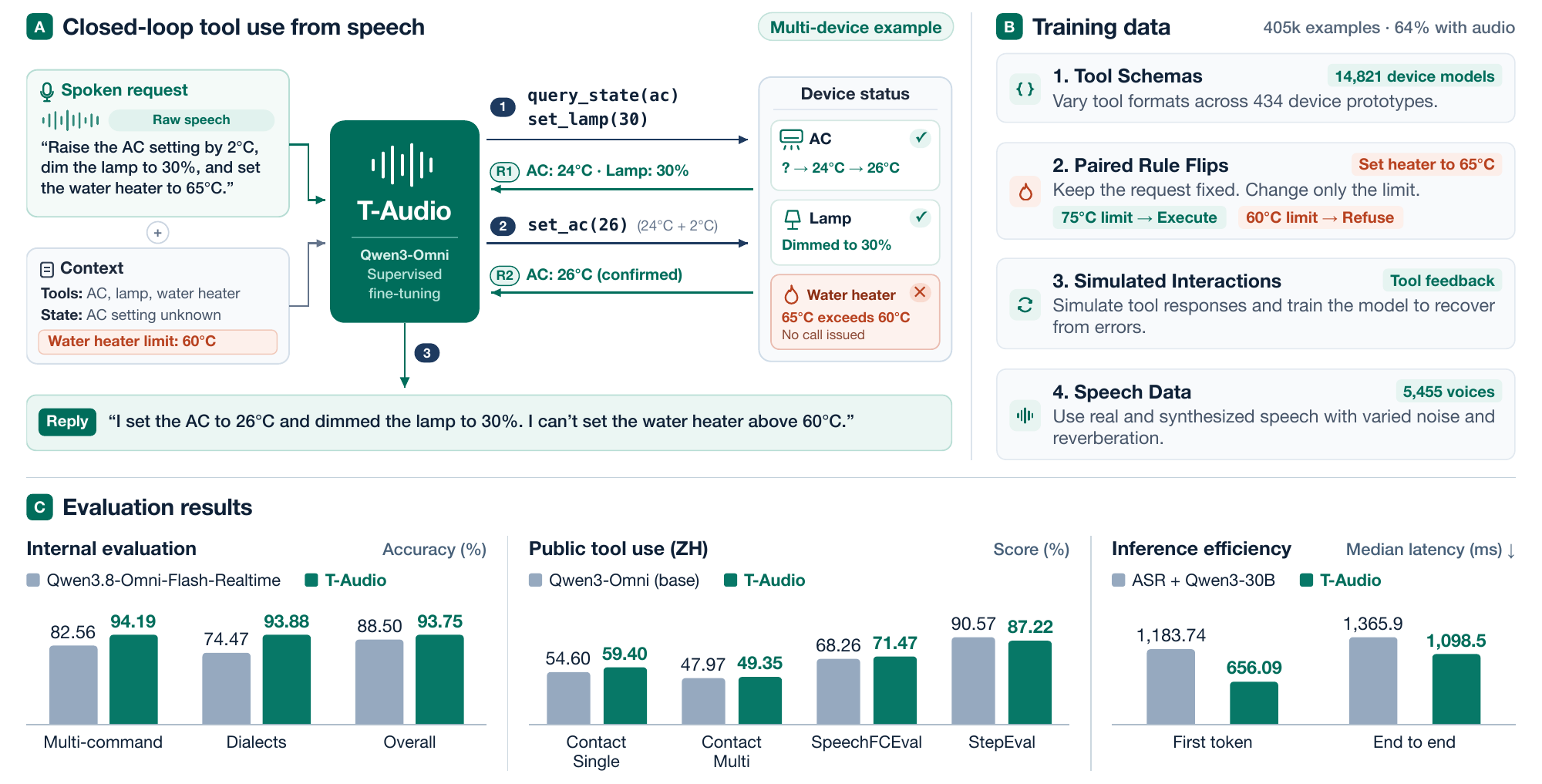}%
\fi
\par\vspace{-3pt}\caption{\textbf{Overview of T-Audio.} (A) Multi-device tool use from speech (shown in English). (B) Training data. (C)~Internal accuracy, scores on Chinese public tool-use tasks, and median latency at 64 concurrent requests.}
\label{fig:study}
\end{figure}

%% file: sections/01_introduction.tex
\section{Introduction}
\label{sec:intro}

Tool use has become a fundamental capability of large language models (LLMs), enabling them to interact with external systems, access information, and perform tasks on behalf of users~\citep{yao2023react,schick2023toolformer,patil2024gorilla}.
With the emergence of audio large language models (Audio LLMs), a natural next step is to bring tool use to spoken interactions.
However, reliable tool use from speech requires more than accurate speech recognition.
Models must interpret spoken requests across diverse speakers, dialects, and acoustic conditions while grounding them in the available tools and their constraints.
Consider, for example, a user asking a voice assistant to adjust several devices in a single utterance (\Cref{fig:study}(A)).
While dimming a lamp may require only a single tool call, raising the air conditioner temperature by 2$^{\circ}$C requires first querying its current setting, and a request to set the water heater to 65$^{\circ}$C may need to be declined if it exceeds the permitted limit.
Such interactions require models to reason about the current system state, follow context-dependent rules, and adapt their actions based on execution feedback.

A common approach to spoken tool use is to cascade an automatic speech recognition (ASR) system with a tool-capable LLM.
Although this approach leverages the tool-use capabilities of text-based LLMs, transcription errors can propagate to downstream tool selection and argument generation.
Audio LLMs offer an alternative by processing speech and textual context jointly~\citep{xu2025omni}.
However, strong speech understanding and general conversational abilities do not necessarily translate into reliable tool use, where even a small error in a tool argument can change the outcome.
Existing tool-use training datasets are largely text-based~\citep{liu2024apigen,liu2025toolace,prabhakar2025apigenmt}, while speech datasets often lack explicit supervision for tool selection, argument generation, and multi-step execution~\citep{fan2019cnceleb,fu2021aishell4}.
Bridging this gap requires training data that captures both the acoustic diversity of spoken interactions and the complexity of real-world tool use.

To address these challenges, we introduce \textbf{T-Audio}, an audio large language model with enhanced tool-use capabilities.
T-Audio jointly processes speech and contextual information, including tool definitions, operating rules, and dialogue history, to directly generate structured tool calls and natural language responses without intermediate transcription.
By separating the construction of tool-use interactions from speech synthesis, we can vary speakers and acoustic conditions while keeping the dialogue context and target actions fixed.
We fine-tune Qwen3-Omni-30B-A3B~\citep{xu2025omni} on a mixture of approximately 405k audio-text and text-only examples focused on Chinese-language voice interactions.

As illustrated in \Cref{fig:study}(B), our tool-use corpus combines real-world user interactions, open-source datasets, and synthetic data derived from device specifications.
These sources provide natural examples of how users phrase requests, broad coverage of tools and tasks, and fine-grained control over interaction scenarios, respectively.
We vary tool schemas to encourage generalization to unfamiliar interfaces.
To teach models to follow the active rules, we pair examples that differ in just one constraint while keeping the request, tools, and device state fixed.
For example, the assistant should set a water heater to 65$^{\circ}$C under a 75$^{\circ}$C limit but decline the same request under a 60$^{\circ}$C limit.
We use a stateful simulator to generate and verify multi-step interactions in which the assistant responds to execution feedback and recovers from errors.

To capture the acoustic diversity of spoken interactions, we combine original user recordings with speech synthesized using multiple text-to-speech (TTS) engines and 5,455 reference voices.
Real recordings capture natural variation in speech, while synthesis lets us cover complex tool-use scenarios for which real recordings are difficult to obtain.
We augment a subset of the synthesized conversations with background noise, room reverberation, microphone distortion, and audio frame loss to simulate a range of recording conditions.

\lead{Main contributions}
\begin{enumerate}
    \item \textbf{Tool use in Audio LLMs.} T-Audio generates tool calls and natural language responses directly from speech and context, using execution feedback to guide subsequent actions.
    \item \textbf{A scalable multi-source data pipeline.} We combine real interactions, open-source data, and simulator-verified examples across varied tool schemas and rules. Speech synthesis complements original user recordings by covering scenarios that are difficult to capture in practice (\Cref{sec:data-construction,sec:s2tv2-data}).
    \item \textbf{Evaluation of spoken tool use.} We evaluate tool-use accuracy, speech robustness, and inference efficiency on internal and public benchmarks (\Cref{sec:main-eval}). On 12,062 internal spoken requests, T-Audio achieves 93.75\% accuracy, 5.25 percentage points above the strongest commercial speech baseline, with particularly large gains on dialectal and multi-command requests (\Cref{fig:study}(C)). Across 12 public tool-use tasks, its mean score remains close to that of its backbone. It also reduces median end-to-end latency relative to an ASR--LLM cascade in all five Chinese tool-use settings.
\end{enumerate}

\section{Related Work}
\lead{Tool Use and Data Synthesis}
Early work explored how language models could interleave reasoning with actions~\citep{yao2023react} and learn when and how to call external APIs~\citep{schick2023toolformer}.
Subsequent studies addressed generalization across tool interfaces~\citep{yuan2024easytool,lin2025hammer} and the construction of reliable training data at scale. ToolACE synthesizes and verifies dialogues across diverse APIs~\citep{liu2025toolace}, while APIGen-MT simulates interactions between users and agents to generate verifiable multi-turn trajectories~\citep{prabhakar2025apigenmt}.

Spoken tool use poses a dual challenge. When the user's intent and context remain fixed, changes in speaker or background noise should leave the correct action unchanged. Conversely, a change in an operating rule can require a different action even when the spoken request is identical.
Drawing on counterfactual data augmentation~\citep{kaushik2020cad}, we construct pairs of interactions in which a single rule changes the required action.

\lead{Audio Language Models and Spoken Tool Use}
Audio language models such as SALMONN, Qwen2-Audio, and Qwen3-Omni can process speech alongside textual instructions~\citep{tang2024salmonn,chu2024qwen2audio,xu2025omni}.
Audio2Tool compares speech models with cascaded ASR--LLM systems on spoken tool use across domains and acoustic conditions~\citep{pahwa2026audio2tool}.
\citet{peng2026spokenfc} formulate spoken language understanding as function calling and train SpokenFC-7B using reinforcement learning. Their SFC-Bench includes multi-intent requests and multi-turn dialogues in which users supply missing arguments.

Recent work has extended spoken tool use to interactive environments. $\tau$-Voice~\citep{ray2026tauvoice} evaluates whether full-duplex voice agents can complete multi-turn tasks while following domain policies and using tools. SpeechGym~\citep{fan2026speechgym} enables online reinforcement learning through direct speech interactions between an agent and a simulated user.

Our work explores a complementary approach to enhancing spoken tool use through large-scale supervised data construction. We combine real-world interactions and simulator-verified trajectories with diverse tool schemas, operating rules, and acoustic conditions.

\lead{Speech Data Construction and Evaluation}
Advances in zero-shot text-to-speech synthesis, including CosyVoice~2, VoxCPM2, and Qwen3-TTS~\citep{du2024cosyvoice2,zhou2026voxcpm2,hu2026qwen3tts}, have made it possible to generate large-scale speech corpora with diverse speaker characteristics.
Acoustic augmentation techniques, such as simulating room reverberation and adding background noise, further extend the range of recording conditions represented in training data~\citep{ko2017rir}.

Recent benchmarks evaluate complementary aspects of spoken interaction. VoiceBench~\citep{chen2026voicebench} examines the robustness of voice assistants to variations in speakers, environments, and spoken content, while VoiceAgentBench~\citep{jain2025voiceagentbench} evaluates tool selection and the correctness of tool calls in multi-tool and multi-turn scenarios.
Our evaluation combines public benchmarks with real-world spoken requests to assess tool-use accuracy and speech robustness. We also compare the inference efficiency of end-to-end and cascaded systems.

%% file: sections/02_text_data.tex
\section{Data Construction and Model Training}
\label{sec:data-construction}
\subsection{Overview}
\label{sec:data-overview}
\begin{figure}[H]
\centering
\includegraphics[width=\linewidth]{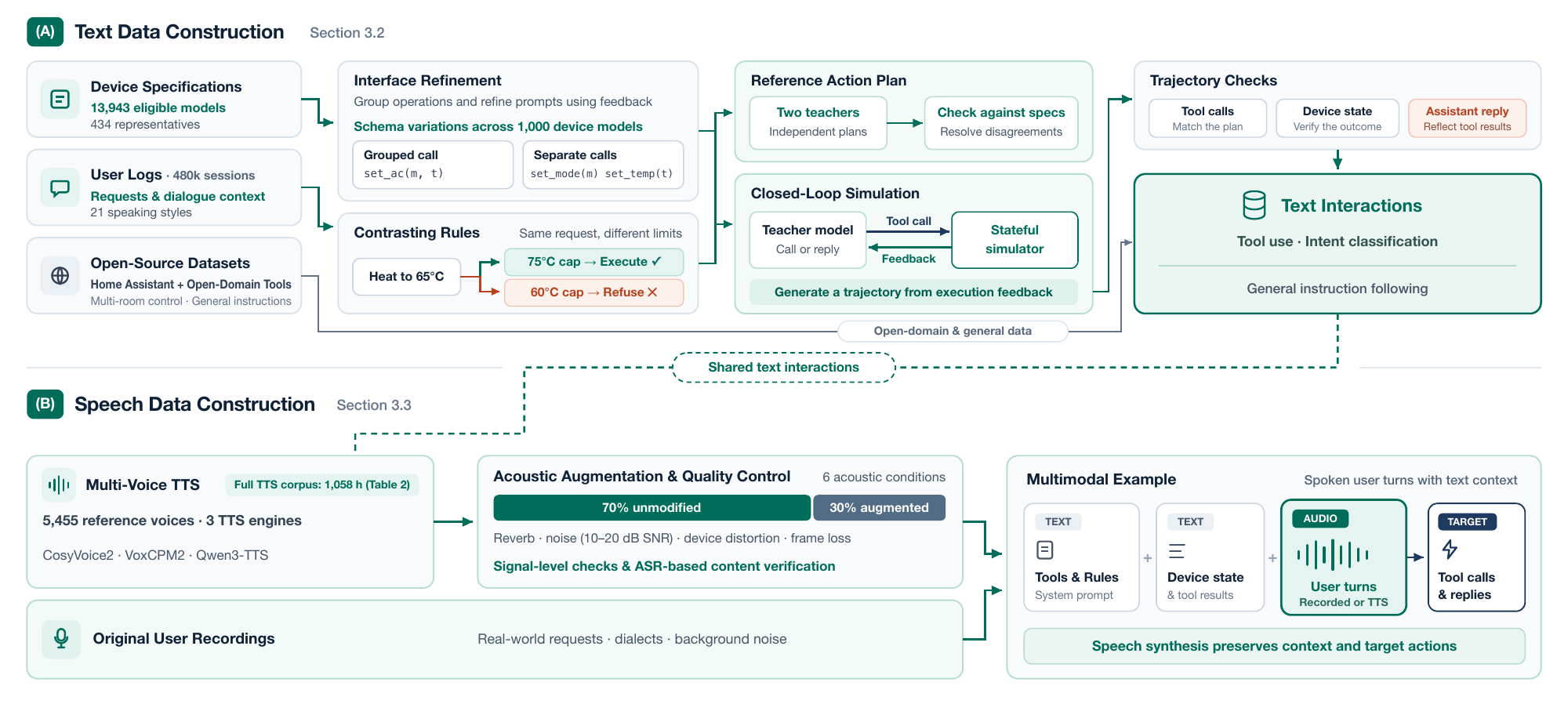}
\caption{\textbf{Data construction for spoken tool use.} (A)~We construct and verify text interactions across tool schemas and operating rules. (B)~Original recordings and synthesized speech provide the spoken user turns. The dashed line indicates interactions shared by the text and speech synthesis corpora.}
\label{fig:data-pipeline}
\end{figure}

Collecting recordings that cover a wide range of tool-use scenarios across speakers and acoustic conditions is difficult. To vary the interaction and its acoustic setting independently, we separate the construction of tool-use interactions from speech synthesis (\Cref{fig:data-pipeline}).

We draw on real-world user interactions, open-source datasets, and device specifications to construct text examples covering a range of tool schemas and operating rules (\Cref{sec:text-data}). A stateful simulator provides execution feedback and helps verify multi-step interactions.

To introduce acoustic diversity, we combine original user recordings with synthesized speech (\Cref{sec:speech-data}). For speech synthesis, we sample from the constructed text interactions and vary speaker characteristics and acoustic conditions while preserving the dialogue context and target actions. The final training mixture contains approximately 405k examples, including both spoken and text-only interactions (\Cref{sec:s2tv2-data}).

\subsection{Text Data Construction}
\label{sec:text-data}
We combine existing text datasets with interactions constructed specifically for tool use. For device control, we vary tool interfaces, operating rules, user requests, and initial device states to generate diverse interactions and verify the resulting trajectories in a stateful simulator.

\subsubsection{Data Sources}
\label{sec:text-sources}
Our text corpus draws on three complementary sources.
\begin{enumerate}
    \item \textbf{Open-source datasets.} To extend coverage beyond device control, we draw on 18,076 distinct external APIs from ToolACE~\citep{liu2025toolace}, APIGen-MT~\citep{prabhakar2025apigenmt}, EnvScaler~\citep{song2026envscaler}, and When2Call~\citep{ross2025when2call}. These datasets cover single and parallel tool calls, nested arguments, and requests for which no available tool applies. We also incorporate multi-room control examples from Home Assistant and general instruction-following data.
    \item \textbf{Real-world user interactions.} We extract user requests from 480,000 production sessions and appliance control logs to capture colloquial expressions, incomplete requests, and self-corrections. Our in-house datasets also cover intent classification, web search, and everyday assistant tasks such as travel planning and parcel tracking.
    \item \textbf{Specification-driven synthesis.} We use publicly available IoT device specifications covering 14,821 device models across 161 appliance categories to derive over 289,000 device-level function definitions. These specifications allow us to vary tool interfaces and operating constraints while keeping interactions consistent with device capabilities, even in scenarios rarely observed in user logs.
\end{enumerate}

\subsubsection{Tool Interface and Rule Design}
\label{sec:consolidation}\label{sec:compilation}
\lead{Device function consolidation}
A single device can expose dozens of fine-grained functions, making it difficult for a language model to choose among similar tools. We group related functions by device component and user intent. For one air conditioner model, we consolidate eight functions into two tools. The \texttt{get\_status} tool queries device state, while \texttt{climate} controls power, mode, target temperature, and fan speed. Each call maps deterministically to the underlying operations, and automated checks verify that all original operations remain accessible.

\lead{Representative device selection}
To avoid refining nearly identical interfaces repeatedly, we select up to three representative models per category from the 13,943 models with complete function definitions. Within each category, we compute a weighted average of two Jaccard similarities, assigning 0.75 to supported operations and 0.25 to full operation signatures, which also capture parameter constraints and output types. A representative covers models with a similarity score of at least 0.75. At each step, we select the representative that covers the largest number of previously uncovered models. This yields 434 representative models across 159 categories.

\lead{LLM-assisted interface refinement}
We develop an iterative procedure that uses errors on development requests to refine tool interfaces and system prompts. For each representative device, we prompt an LLM to draft an interface and a system prompt from the device specifications. In each round, our evaluator decodes the predicted calls and checks the underlying operations and argument values against the reference. We use the discrepancies to guide the LLM in revising tool groupings, names, descriptions, and the system prompt before retesting.

Our experiments use DeepSeek-V4.1-Flash for both interface refinement and tool use. After freezing the refined interfaces and prompts, we compare the original and refined versions on the same 12 held-out requests per device model. For requests requiring tool use, the underlying operations and argument values must match the reference exactly, regardless of order. Otherwise, the model must refrain from calling tools and provide an appropriate explanation or clarification. The refined interfaces expose 66.48\% fewer functions while retaining all 8,023 underlying operations. With the corresponding system prompts, task success rises from 94.18\% to 97.73\% (\Cref{tab:consolidation}).

\begin{table}[!htb]
\centering
\caption{Original and refined tool interfaces with their respective system prompts. Both configurations are evaluated with DeepSeek-V4.1-Flash on the same 5,208 held-out requests across 434 device models.}
\label{tab:consolidation}
\small
\begin{tabularx}{\linewidth}{@{}Yrrr@{}}
\toprule
Measure & Original & Refined & Change \\
\midrule
Exposed functions & 8,023 & 2,689 & $-66.48\%$ \\
Underlying operations covered & 8,023 & 8,023 & 0 \\
Task success rate & 94.18\% & 97.73\% & $+3.55$ pp \\
\bottomrule
\end{tabularx}
\end{table}

\lead{Tool schema diversification}
While function consolidation simplifies tool use for individual devices, voice assistants must also generalize across different interfaces. We build a library of tool interfaces for 1,000 device models, including the 434 representative models and 566 others, each matching a representative model in both operations and parameter constraints. To encourage models to interpret the supplied tool definitions, we vary how operations are grouped into functions and how arguments are represented (\Cref{fig:data-pipeline}(A)).

For example, setting the cooking temperature and duration on an air fryer requires a single multi-argument call under one interface and two separate calls under another. Other variations include generic key-value interfaces, nested argument structures, and alternative call serialization formats. To discourage memorization of fixed mappings from requests to tool calls, we avoid systematically replicating the same requests across schemas.

\lead{Operating rules and response conventions}
Beyond tool schemas, we vary the operating rules that govern how assistants use the available tools. Even with identical tools and device states, different rules may require different actions for the same request. For example, when a request contains both valid and invalid commands, one policy may allow the assistant to execute the valid commands, while another requires rejecting the entire request.

We also vary response conventions, including whether the assistant must wait for execution feedback before replying, provide a natural language response alongside a tool call, or communicate through a dedicated response tool. Together, the tool definitions, operating rules, and response conventions constitute a device contract.

\subsubsection{User Requests and Interaction Environments}
\label{sec:multiroom}
\lead{User request collection and synthesis}
We collect and de-identify user requests and their dialogue histories from production logs to preserve natural characteristics of spoken interaction, including implicit references (``turn it up two degrees'') and self-corrections (``turn off the light, wait, just dim it''). We retain relevant dialogue history as context and regenerate the assistant's response to the current request to avoid propagating errors from the original system.

For device categories and interaction scenarios underrepresented in production logs, we synthesize additional requests using real user utterances and multi-turn dialogues as few-shot examples. An analysis of 10,000 real user requests across 20 device categories yielded 21 speaking styles. We sample utterances by style to vary how the synthesized requests are phrased.

\lead{Multi-device and multi-room environments}
To model requests involving several devices, we include room assignments, device states, and available scenes in the same prompt. The scenarios range from coordinating several devices in one utterance to managing scenes and automations across multiple turns. Some require the assistant to query scene and device identifiers before acting. Others test whether it can distinguish similar devices in different rooms or decline a request when the specified device is unavailable or lacks the required capability.

\subsubsection{Trajectory Synthesis and Verification}
\label{sec:receipts}
\lead{Multi-teacher action planning}
Given a user request and an initial device state sampled within valid bounds, GLM-5.3 and DeepSeek-V4.1-Flash independently propose action plans. We validate each plan against the device contract and hardware specifications, including parameter ranges, step sizes, and read/write permissions. In 36,146 of the 39,001 retained cases with two valid plans (92.68\%), the teachers agreed on the operations and argument values at every step. When the plans differ, we ask one of the teachers to review both proposals against the specifications and produce a final plan.

\lead{Closed-loop simulation}
The verified action plans serve as references for evaluating tool-use trajectories. To generate these trajectories, a teacher model interacts with a stateful device simulator through the available tool interfaces. The simulator validates each tool call, updates the device state when a command succeeds, and returns the result to the teacher. Based on this feedback, the teacher decides whether to make another call or respond to the user. We also simulate timeouts, rejected commands, and missing sensor readings.

We check the sequence of operations against the reference plan and its accepted alternatives, verify the resulting device state, and check that the response reflects the execution feedback. Only trajectories that pass these checks are retained.

\lead{Paired examples with contrasting rules}
We create paired examples in which changing a single operating rule changes the required action. The user request, available tools, and device states remain fixed.
For example, setting a water heater to $65^\circ\text{C}$ executes normally under a $75^\circ\text{C}$ limit but is refused under a $60^\circ\text{C}$ cap.

%% file: sections/03_speech_data.tex
\subsection{Speech Data Construction}
\label{sec:speech-data}
\subsubsection{Data Sources}
\label{sec:speech-sources}
\lead{Recorded speech}
Our production logs contain user recordings and their corresponding ASR transcripts. We use the original recordings as speech input to preserve natural variation in pronunciation, speaking volume, and background noise.

\lead{Text sources for speech synthesis}
To supplement the recorded speech, we synthesize user utterances from text data covering smart-home interactions, intent classification, other tool-use tasks, and general instruction following. This expands coverage of requests that are rare in production recordings, such as complex multi-device commands.

\subsubsection{Multi-Voice Speech Synthesis}
\label{sec:speech-convert}\label{sec:speech-voices}
For each dialogue, we convert all user utterances into speech while retaining system prompts, tool definitions, device states, assistant responses, and tool outputs as text. The resulting multimodal dialogue preserves the original order of interactions.

To introduce speaker diversity while maintaining consistency within each dialogue, we build a pool of 5,455 reference voices from in-house recordings, public speech corpora, and synthetically designed voices. Each dialogue is assigned a language-matched reference voice for all user turns.

We further diversify the synthesized speech by using three zero-shot text-to-speech (TTS) systems, CosyVoice2~\citep{du2024cosyvoice2}, VoxCPM2~\citep{zhou2026voxcpm2}, and Qwen3-TTS~\citep{hu2026qwen3tts}. These systems exhibit distinct characteristics in timbre preservation, pitch variation, and speaking rate, as quantified in Appendix~\ref{sec:tts-processing}.

\subsubsection{Acoustic Augmentation and Quality Control}
\label{sec:speech-acoustics}
\lead{Acoustic augmentation}
To simulate acoustic conditions encountered in real-world interactions, we augment 30\% of synthesized conversations with room reverberation, background noise, device-induced distortions, or a combination of these effects and audio frame loss. The remaining 70\% are kept clean. For additive noise, we sample signal-to-noise ratios between 10 and 20~dB, drawing 80\% of noise segments from a pool of 1,017 clips extracted from production recordings and the rest from public sound datasets.

\lead{Quality control}
Signal-level checks and ASR-based content verification help detect near-silent audio, mismatches with the source text, unintended reproduction of reference speech, and abnormal repetition.
The resulting corpus contains \textbf{1,058 hours of audio} across 148,611 conversations and 238,845 user turns (\Cref{tab:synthesized-speech}).
Appendix~\ref{sec:tts-processing} details the synthesis settings, acoustic conditions, and quality checks.

\begin{table}[H]\centering
\caption{Composition of the synthesized speech corpus after quality control.}
\label{tab:synthesized-speech}\small
\begin{tabularx}{\linewidth}{@{}Yrrr@{}}
\toprule
Data Category & Conversations & User Turns & Hours\\
\midrule
Smart-Home Interactions & 36,595 & 117,335 & 114.73\\
Intent Classification and Tool Use & 103,516 & 112,890 & 717.41\\
General Instructions & 8,500 & 8,620 & 225.88\\
\midrule
\textbf{Total} & \textbf{148,611} & \textbf{238,845} & \textbf{1,058.02}\\
\bottomrule
\end{tabularx}
\end{table}

\subsection{Model Training}
\label{sec:model-training}
\subsubsection{Training Data Mixture}
\label{sec:s2tv2-data}
We jointly train T-Audio on spoken and text-only interactions to preserve its general language capabilities and provide complementary supervision across modalities. Text-only examples broaden the coverage of instruction following, dialogue, and tool use, while spoken examples teach the model to perform these tasks directly from speech under diverse acoustic conditions.

The training mixture comprises \textbf{404,615 examples}, of which 258,771 (63.95\%) contain original or synthesized speech and 145,844 (36.05\%) are text-only. Each example may span multiple dialogue turns. \Cref{tab:s2tv2-mix} reports the number of examples by dataset group and input modality before filtering and sequence packing.

\begin{table}[H]\centering
\caption{Composition of the T-Audio training mixture. The multi-domain tool-use datasets include smart-home control, in-vehicle assistance, and web search.}
\label{tab:s2tv2-mix}\small
\begin{tabularx}{\linewidth}{@{}Yrrr@{}}
\toprule
Dataset Group & Total & With Audio & Text Only\\
\midrule
Multi-Domain Tool Use & 172,815 & 164,274 & 8,541\\
General Instruction Following \& ASR & 118,289 & 51,399 & 66,890\\
Intent Classification & 66,861 & 14,911 & 51,950\\
Spoken Dialogue \& Chat & 29,600 & 15,162 & 14,438\\
Negative Examples & 9,000 & 9,000 & 0\\
Web Search (Dedicated Dataset) & 8,050 & 4,025 & 4,025\\
\midrule
\textbf{Total} & \textbf{404,615} & \textbf{258,771} & \textbf{145,844}\\
\bottomrule
\end{tabularx}
\end{table}

\begin{samepage}
\lead{Smart-home interaction}
The smart-home subset covers multi-device control, multi-turn interactions with execution feedback, and manually verified corrections to prior errors. Speech inputs include regional dialects, low-volume speech, overlapping speakers, and household noise.
\par\end{samepage}

\lead{When not to call tools}
To reduce unintended tool calls, we include 9,000 spoken examples in which the current user request requires no tool invocation. These cover casual conversation, command-like utterances that require no action, requests beyond device capabilities, and follow-up requests that can be answered using previous execution results.

\subsubsection{Supervised Fine-Tuning}
\label{sec:training-configuration}
We build T-Audio on Qwen3-Omni-30B-A3B-Instruct~\citep{xu2025omni}. During supervised fine-tuning (SFT), we freeze the audio encoder backbone and jointly optimize the audio projection layers and the language model.

Spoken and text-only interactions share the same autoregressive training objective. Given the dialogue context, T-Audio learns to generate structured tool calls, natural language responses, or both. We compute the language modeling loss only on designated assistant outputs. System prompts, tool definitions, user inputs, and tool results serve as context. In multi-turn interactions, we selectively mask earlier assistant outputs. For example, in 1,500 follow-up examples where no further tool call is needed, we retain previous tool calls and execution results as context and supervise only the final assistant response.

We train in BF16 with a global batch size of 128 and pack examples into sequences of up to 16,384 tokens. The learning rate increases linearly to $1.8\times 10^{-5}$ over the first 3\% of the scheduled steps and then follows a cosine decay schedule. We evaluate the checkpoint at step 702 (approximately 1.5 epochs). Appendix~\ref{sec:recipes} provides additional training details.

%% file: sections/04_main_evaluation.tex
\section{Evaluation}
\label{sec:main-eval}
We evaluate \emph{T-Audio} on an internal Chinese benchmark and public speech benchmarks covering spoken tool use, intent recognition, and speech understanding.
For inference efficiency, we compare its latency and throughput with those of a cascaded ASR--LLM pipeline.

\FloatBarrier
\input{sections/04_household_public}

\FloatBarrier

%% file: sections/04_household_public.tex
\subsection{Internal Benchmark for Spoken Tool Use}
\label{sec:home702}
We construct an internal benchmark of 12,062 spoken requests in Chinese drawn from real-world use cases across smart homes, in-vehicle assistants, and mobile applications.
The four subsets cover device control and intent routing (8,453 requests), multi-scenario control (2,877), dialectal commands (474), and multi-command control (258).
The multi-scenario subset covers variations in background noise and microphone distance. In the multi-command subset, a single utterance contains several instructions.

Task accuracy is the percentage of requests handled correctly.
For intent routing, we compare the normalized name of the first predicted tool with the reference label.
For device control, we combine task-specific checks with semantic judgments from DeepSeek-V4.1-Flash to assess the requested actions and key arguments, including cases where no tool call is appropriate.
Each multi-command request is scored as a whole, allowing equivalent ways to achieve the intended outcome.

We compare \emph{T-Audio} with four open-weight speech models, including its original \emph{Qwen3-Omni-30B-A3B-Instruct} backbone, and three commercial real-time speech models (\Cref{tab:home702}).
To examine how transcription errors affect downstream tool use, we compare performance on automatic transcripts from \emph{Qwen3-ASR-1.7B} and on reference transcripts.
We use \emph{Qwen3-30B-A3B-Instruct-2507} without further fine-tuning for both transcript-based baselines.
All systems are evaluated on the same set of requests.

\begin{table}[H]\centering
\caption{Task accuracy (\%) on our internal speech benchmark. Overall accuracy is computed across all 12,062 requests, with each request weighted equally. \textbf{Bold} and \underline{underlined} values indicate the best and second-best results in each column, respectively.}
\label{tab:home702}
\small\setlength{\tabcolsep}{5.5pt}
\begin{tabularx}{\linewidth}{@{}Yrrrrr@{}}
\toprule
System
& \shortstack[r]{Device control\\\& intent routing}
& \shortstack[r]{Multi-scenario\\control}
& \shortstack[r]{Dialectal\\commands}
& \shortstack[r]{Multi-command\\control}
& Overall \\
\midrule
\multicolumn{6}{@{}l}{\textit{Open-weight speech models}} \\
Qwen3-Omni-30B-A3B-Instruct  & 79.07 & 73.48 & 58.23 & 74.81 & 76.83 \\
Fun-Audio-Chat-8B            & 71.84 & 59.68 & 54.22 & 57.75 & 67.95 \\
Step-Audio-2-mini            & 72.05 & 53.56 & 56.33 & 50.00 & 66.55 \\
MiniCPM-o 4.5                & 62.84 & 70.11 & 42.19 & 61.24 & 63.73 \\
\addlinespace
\multicolumn{6}{@{}l}{\textit{Commercial real-time speech models}} \\
Qwen3.8-Omni-Flash-Realtime  & \underline{92.38} & 79.94 & 74.47 & \underline{82.56} & \underline{88.50} \\
Doubao-Seed-Realtime 1.0     & 91.25 & 85.68 & 63.92 & 73.26 & 88.46 \\
MiniCPM-o 5.5 Realtime      & 73.97 & 40.04 & 23.00 & 47.67 & 63.31 \\
\addlinespace
\multicolumn{6}{@{}l}{\textit{Transcript-based systems}} \\
ASR + Qwen3-30B              & 83.96 & 77.62 & 63.71 & 71.32 & 81.38 \\
Ref + Qwen3-30B              & 84.64 & \underline{86.51} & \underline{81.86} & 78.68 & 84.85 \\
\midrule
\rowcolor{MMTealLight!85}
\textbf{T-Audio}      & \textbf{93.20} & \textbf{95.31} & \textbf{93.88} & \textbf{94.19} & \textbf{93.75} \\
\bottomrule
\end{tabularx}
\noteunder{ASR and Ref denote automatic and reference transcripts, respectively, both processed by \emph{Qwen3-30B-A3B-Instruct-2507}.}
\end{table}

\emph{T-Audio} achieves the highest accuracy across all four categories, with an overall accuracy of \textbf{93.75\%} (\Cref{tab:home702}).
This represents a gain of 16.92 percentage points over its original \emph{Qwen3-Omni} backbone and 5.25 points over the strongest commercial baseline, \emph{Qwen3.8-Omni-Flash-Realtime}.
\emph{T-Audio} also outperforms \emph{Qwen3-30B-A3B-Instruct-2507} by 8.90 points even when the latter receives reference transcripts.

The largest gains over the best baseline in each category occur on dialectal and multi-command requests (12.02 and 11.63 percentage points, respectively).
The gap between the two transcript-based systems is widest on dialectal commands, where replacing automatic transcripts with reference transcripts raises accuracy from 63.71\% to 81.86\%.
On multi-command requests, \emph{T-Audio} leads the reference-transcript baseline by 15.51 points (94.19\% vs.\ 78.68\%).

\subsection{Public Speech Benchmarks}
\label{sec:public702}
To assess how well \emph{T-Audio} generalizes beyond our internal benchmark and retains its general speech understanding capabilities, we evaluate it on nine public benchmarks (\Cref{tab:public702}).
These benchmarks cover spoken tool use, intent classification, entity extraction, and speech recognition under real-world noise.
We compare \emph{T-Audio} with the same four open-weight speech models evaluated in \Cref{sec:home702}, including its original \emph{Qwen3-Omni} backbone.
All five models are evaluated locally using greedy decoding. We use vLLM~0.27.1 for \emph{T-Audio} on these benchmarks.
We constrain outputs to task-specific JSON formats except on speech recognition tasks and the single-turn \emph{Contact-Attendant} task.
For tool calls, these constraints specify the output structure without restricting tool names or argument values.
Malformed or truncated tool calls are counted as incorrect.

\begin{table}[H]\centering
\caption{Performance (\%) of five audio language models on public speech benchmarks. Lower is better for CER and WER. \textbf{Bold} and \underline{underlined} values indicate the best and second-best results in each row, respectively.}
\label{tab:public702}
\small\setlength{\tabcolsep}{4.5pt}\renewcommand{\arraystretch}{1.14}
\setlength{\aboverulesep}{0.5pt}\setlength{\belowrulesep}{0.8pt}
\begin{tabularx}{\linewidth}{@{}Ylr rrrr>{\columncolor{MMTealLight!75}}r@{}}
\toprule
 & & & \multicolumn{5}{c@{}}{Audio Language Models}\\
\cmidrule(l){4-8}
Task & Metric & $n$ & Mini & Fun & Step & Omni & \textbf{T-Audio}\\\midrule
\multicolumn{8}{@{}l}{\textit{Spoken Tool Use}}\\
Audio2Tool EN & Names & 30,733 & 43.30 & 90.69 & \textbf{93.29} & \underline{91.33} & 89.85\\
BFCL v3 Audio EN & Calls & 1,240 & 35.16 & \underline{76.53} & 56.21 & \textbf{79.11} & 74.92\\
SpeechFCEval ZH & Calls & 964 & 52.18 & 64.21 & 50.41 & \underline{68.26} & \textbf{71.47}\\
SpeechFCEval EN & Calls & 950 & 19.68 & \textbf{82.42} & 72.11 & \underline{79.79} & 78.74\\
StepEval ZH & Route & 1,463 & 85.10 & \underline{89.20} & 72.93 & \textbf{90.57} & 87.22\\
VoiceAgentBench EN & Calls & 1,845 & 26.67 & \underline{43.96} & 31.44 & 42.71 & \textbf{45.96}\\
Contact ZH multi & Calls & 1,159 & 47.20 & 41.07 & 38.40 & \underline{47.97} & \textbf{49.35}\\
Contact ZH single$^{\dagger}$ & Fields & 771 & 21.01 & 29.44 & 16.08 & \underline{54.60} & \textbf{59.40}\\
Contact mixed multi & Calls & 319 & 25.70 & 36.05 & 35.42 & \textbf{46.71} & \underline{43.89}\\
Contact mixed single$^{\dagger}$ & Fields & 291 & 45.36 & 51.89 & 50.86 & \textbf{61.17} & \underline{60.82}\\
Contact EN multi & Calls & 473 & 16.07 & 32.14 & 32.14 & \textbf{52.43} & \underline{51.16}\\
Contact EN single$^{\dagger}$ & Fields & 438 & 32.42 & 44.29 & 51.37 & \underline{62.79} & \textbf{64.16}\\
\midrule
\textit{Mean (12 Tool-Use Tasks)} & & & 37.49 & 56.82 & 50.06 & \textbf{64.79} & \underline{64.75}\\
\midrule
\multicolumn{8}{@{}l}{\textit{Speech Recognition and Understanding}}\\
Voices ZH & CER$\downarrow$ & 2,500 & 10.73 & 23.64 & 8.93 & \underline{6.62} & \textbf{4.86}\\
Voices EN & WER$\downarrow$ & 2,500 & 11.77 & 18.90 & 14.72 & \textbf{7.34} & \underline{9.49}\\
AISHELL-NER ZH & F1 & 7,176 & 38.15 & \textbf{57.91} & 34.85 & \underline{57.44} & 53.11\\
SLURP EN & Intent & 13,078 & 34.06 & 51.01 & 54.77 & \textbf{63.69} & \underline{59.52}\\
\bottomrule
\end{tabularx}
\noteunder{Mini = MiniCPM-o 4.5, Fun = Fun-Audio-Chat-8B, Step = Step-Audio-2-mini, Omni = Qwen3-Omni-30B-A3B-Instruct. ZH/EN = Chinese/English, mixed = code-switching. Contact = Contact-Attendant (multi-turn validation, single-turn test), Voices = Voices-in-the-Wild, StepEval = StepEval-Audio-Toolcall. Calls = tools and arguments, Fields = action and all fields, Names = tool names and counts, Route = tool selection, F1 = entity micro-F1. The mean weights all 12 tool-use tasks equally. $^{\dagger}$Chinese names are mapped to English display names by exact directory lookup (\Cref{sec:diag702}).}
\end{table}

Across the 12 public tool-use tasks in \Cref{tab:public702}, \emph{T-Audio} achieves an average score of 64.75\%, comparable to that of its \emph{Qwen3-Omni} backbone (64.79\%) and higher than those of the other three models.
\emph{T-Audio} ranks first on five tasks, with gains over \emph{Qwen3-Omni} on both Chinese and English benchmarks.

On \emph{Voices-in-the-Wild}, \emph{T-Audio} reduces the Chinese character error rate from 6.62\% to 4.86\% relative to \emph{Qwen3-Omni}, while its English word error rate increases from 7.34\% to 9.49\%.
Its scores on entity extraction and intent classification are slightly lower than those of \emph{Qwen3-Omni}.
\Cref{sec:diag702} provides additional results and error analysis.

\subsection{Inference Efficiency}
\label{sec:speed702}
To assess the efficiency of end-to-end spoken tool use, we compare \emph{T-Audio} with a cascaded system that transcribes speech using \emph{Qwen3-ASR-1.7B} before generating tool calls with \emph{Qwen3-30B-A3B-Instruct-2507}.
Both systems process the same 2,138 Chinese spoken requests drawn from our internal benchmark, with access to 11 tools.
Each request includes a system prompt and tool definitions totaling approximately 6.6k tokens and requires a short JSON tool call.

We evaluate the two systems separately on the same GPU, allocating 85\% of GPU memory to \emph{T-Audio} and the same total budget to the cascade (15\% for ASR and 70\% for the language model).
Both systems use vLLM~0.34.0 with BF16 precision, CUDA graphs, and prefix caching enabled.
We measure time to first token (TTFT) and end-to-end latency (E2E) from the moment the complete audio input is available to the first visible output and the completion of generation, respectively.
Both metrics include local HTTP overhead and exclude audio capture and device execution.

\begin{table}[H]\centering
\caption{Latency (ms) and throughput for Chinese spoken requests with 11 available tools. \textbf{Bold} marks the lowest median TTFT and end-to-end latency and the highest throughput in each setting. All three configurations produce valid JSON tool calls without truncation on all 2,138 requests.}
\label{tab:speed702}
\small\setlength{\tabcolsep}{3.5pt}
\begin{tabularx}{\linewidth}{@{}ll*{8}{>{\raggedleft\arraybackslash}X}@{}}
\toprule
\multicolumn{2}{@{}l}{\textit{Single requests}} & \multicolumn{2}{c}{TTFT} & \multicolumn{2}{c}{E2E} & TPOT & \multicolumn{3}{c@{}}{Output}\\
\cmidrule(lr){3-4}\cmidrule(lr){5-6}\cmidrule(l){8-10}
Duration & System & P50 & P95 & P50 & P95 & P50 & \multicolumn{3}{c@{}}{Mean tokens}\\
\midrule
1.0--1.8 s & ASR+30B & 118.89 & 139.55 & 150.6 & 253.5 & 1.91 & \multicolumn{3}{c@{}}{20.3}\\
\rowcolor{MMTealLight!35} & T-Audio & 99.07 & 131.16 & 131.6 & 254.3 & 2.07 & \multicolumn{3}{c@{}}{20.9}\\
\rowcolor{MMTealLight!75} & T-Audio + EAGLE-3 & \textbf{82.11} & 87.67 & \textbf{91.6} & 121.0 & 0.51 & \multicolumn{3}{c@{}}{20.9}\\
2.2--3.2 s & ASR+30B & 132.29 & 148.88 & 162.0 & 307.8 & 1.90 & \multicolumn{3}{c@{}}{25.0}\\
\rowcolor{MMTealLight!35} & T-Audio & 108.37 & 134.81 & 152.8 & 310.9 & 2.64 & \multicolumn{3}{c@{}}{28.5}\\
\rowcolor{MMTealLight!75} & T-Audio + EAGLE-3 & \textbf{74.75} & 85.03 & \textbf{92.2} & 146.6 & 0.78 & \multicolumn{3}{c@{}}{28.5}\\
4.5--8.0 s & ASR+30B & 145.57 & 164.47 & 187.2 & 452.1 & 2.04 & \multicolumn{3}{c@{}}{31.0}\\
\rowcolor{MMTealLight!35} & T-Audio & 119.80 & 140.64 & 155.0 & 437.2 & 2.20 & \multicolumn{3}{c@{}}{33.0}\\
\rowcolor{MMTealLight!75} & T-Audio + EAGLE-3 & \textbf{88.36} & 105.42 & \textbf{112.1} & 188.2 & 0.74 & \multicolumn{3}{c@{}}{33.0}\\
\midrule
\multicolumn{2}{@{}l}{\textit{Concurrent requests}} & \multicolumn{2}{c}{TTFT} & \multicolumn{2}{c}{E2E} & TPOT & \multicolumn{3}{c@{}}{Throughput}\\
\cmidrule(lr){3-4}\cmidrule(lr){5-6}\cmidrule(l){8-10}
$C$ & System & P50 & P95 & P50 & P95 & P50 & Req/s & Tok/s & $\times$RT\\
\midrule
32 & ASR+30B & 740.22 & 924.78 & 886.5 & 1284.6 & 6.61 & 34.74 & 840.3 & 101.3\\
\rowcolor{MMTealLight!35} & T-Audio & 445.23 & 641.38 & 704.6 & 1687.7 & 17.10 & 34.32 & 865.3 & 100.1\\
\rowcolor{MMTealLight!75} & T-Audio + EAGLE-3 & \textbf{423.70} & 560.35 & \textbf{501.1} & 748.1 & 2.90 & \textbf{60.71} & \textbf{1524.7} & \textbf{177.0}\\
64 & ASR+30B & 1183.74 & 1368.63 & 1365.9 & 1800.9 & 9.10 & 45.25 & 1089.2 & 130.9\\
\rowcolor{MMTealLight!35} & T-Audio & 656.09 & 1100.97 & 1098.5 & 2534.2 & 23.95 & 46.76 & 1177.0 & 135.3\\
\rowcolor{MMTealLight!75} & T-Audio + EAGLE-3 & \textbf{615.60} & 1041.93 & \textbf{792.3} & 1237.1 & 5.74 & \textbf{75.94} & \textbf{1903.0} & \textbf{219.8}\\
\bottomrule
\end{tabularx}
\noteunder{Each configuration uses the same 30 clips per duration range for single requests and two runs of 512 clips per concurrency limit $C$. TPOT measures time per subsequent output token. Tok/s counts final output tokens. $\times$RT measures audio seconds processed per wall-clock second. All runs use \texttt{max\_tokens=256} and \texttt{tool\_choice=required}.}
\end{table}

\lead{Median latency}
As shown in \Cref{tab:speed702}, \emph{T-Audio} reduces both median TTFT and median end-to-end latency relative to the cascade across all five settings.
For single requests, the reductions range from 16.7\% to 18.1\% in TTFT and from 5.7\% to 17.2\% in end-to-end latency across the three audio duration ranges.
The reduction in median TTFT becomes more pronounced under concurrent workloads, reaching 39.9\% at $C=32$ and 44.6\% at $C=64$.
Median end-to-end latency decreases by 20.5\% and 19.6\%, respectively.
These gains partly reflect the elimination of a separate ASR stage, which takes a median of 298.7\,ms at $C=32$ and 439.3\,ms at $C=64$.

\lead{Throughput and tail latency}
\emph{T-Audio} achieves comparable request throughput to the cascade at both concurrency levels.
Despite lower median and P95 TTFT, \emph{T-Audio} exhibits higher P95 end-to-end latency.
At $C=64$, P95 end-to-end latency increases from 1.80\,s to 2.53\,s, while median TPOT increases from 9.10\,ms to 23.95\,ms.
Even when both systems generate identical tool calls with the same output token count, \emph{T-Audio} typically takes longer to finish generation after the first visible output (\Cref{sec:serving702}).
This motivates further optimization of the decoding stage.

\lead{Speculative decoding}
To accelerate decoding, we train a single-layer EAGLE-3 draft model while keeping \emph{T-Audio} frozen.
The draft model proposes up to five tokens per verification step, and the two models share the same GPU memory budget as \emph{T-Audio} alone.
Across the five settings in \Cref{tab:speed702}, the mean acceptance length ranges from 5.05 to 5.27 tokens per verification step, including one token from the target model.
At $C=32$ and $C=64$, speculative decoding reduces median TPOT by 83.0\% and 76.0\%, respectively, and more than halves P95 end-to-end latency at both concurrency levels.
Request throughput rises to $1.77\times$ and $1.62\times$ that of \emph{T-Audio} alone, respectively.
With speculative decoding, \emph{T-Audio} achieves lower P95 end-to-end latency and higher request throughput than the cascade at both concurrency levels.
\Cref{sec:serving702} reports the separate English transcription benchmark for reference.

%% file: sections/06_deployment_conclusion.tex
\section{Conclusion}
\label{sec:conclusion}

We present \emph{T-Audio}, an audio language model that directly generates tool calls and natural language responses from speech and contextual information. Our data construction pipeline decouples interaction generation from speech synthesis, allowing us to vary tool interfaces and operating rules independently of speaker characteristics and acoustic conditions. A stateful simulator provides execution feedback for generating and verifying multi-step interactions.

On our internal Chinese benchmark, \emph{T-Audio} achieves 93.75\% accuracy, outperforming the strongest commercial baseline by 5.25 percentage points. Relative to the strongest baseline in each category, the gains are largest for dialectal and multi-command requests. Across 12 public tool-use tasks, its average score remains comparable to that of its \emph{Qwen3-Omni} backbone. Compared with a cascaded ASR--LLM system, \emph{T-Audio} reduces median end-to-end latency in all five settings tested for Chinese tool calls. These results suggest that audio language models can specialize in voice assistant tasks while retaining broader tool-use capabilities.

\lead{Limitations and Future Work}
Compared with its \emph{Qwen3-Omni} backbone, \emph{T-Audio} has a higher word error rate on the English subset of \emph{Voices-in-the-Wild} and lower intent classification accuracy on \emph{SLURP}. Future work could explore how to better preserve these capabilities during domain adaptation.

The text-only experiments in Appendix~\ref{sec:ablations} examine how tool schemas, operating rules, and supervision after tool execution affect tool use. Further experiments could isolate the effects of these design choices and acoustic augmentation on \emph{T-Audio}.

We evaluate \emph{T-Audio} offline using complete user utterances. Extending the model to streaming interactions would require handling turn-taking, user interruptions, and changes in dialogue context in real time.

%% file: sections/appendix_a_training.tex
\section{T-Audio Training Details}
\label{sec:recipes}
\makeatletter
\setlength{\@fptop}{0pt}
\setlength{\@fpsep}{12pt}
\makeatother
\renewcommand{\topfraction}{0.95}
\renewcommand{\bottomfraction}{0.95}
\renewcommand{\textfraction}{0.05}
\renewcommand{\floatpagefraction}{0.85}

We train \emph{T-Audio} using Megatron-LM and MS-SWIFT~\citep{shoeybi2019megatron,zhao2024swift} on the data mixture described in \Cref{sec:s2tv2-data}. \Cref{tab:s2tv2-hparams} summarizes the training hyperparameters.

\begin{table}[!htbp]
\centering
\caption{Training hyperparameters for \emph{T-Audio}.}
\label{tab:s2tv2-hparams}
\small
\begin{tabularx}{\linewidth}{@{}lY@{}}
\toprule
Hyperparameter & Value \\
\midrule
Base model & Qwen3-Omni-30B-A3B-Instruct \\
Trainable modules & Language model and audio projection layers \\
Training precision & BF16 \\
Maximum sequence length & 16,384 tokens \\
Sequence packing & Enabled \\
Global batch size & 128 \\
Micro-batch size per GPU & 1 \\
\addlinespace
Optimizer & AdamW ($\beta_1 = 0.9$, $\beta_2 = 0.95$, $\epsilon = 10^{-8}$) \\
Peak learning rate & $1.8 \times 10^{-5}$ \\
Minimum learning rate & $1.0 \times 10^{-6}$ \\
Learning rate schedule & Cosine decay with 3\% linear warmup \\
Weight decay & 0.1 \\
Gradient clipping & 1.0 \\
MoE load-balancing loss coefficient & 0.001 \\
\addlinespace
Number of GPUs & 8 \\
Expert parallelism & 8 \\
Training schedule & 5 epochs (2,341 steps) \\
Evaluated checkpoint & Step 702 (approximately 1.5 epochs) \\
Random seed & 20261126 \\
\bottomrule
\end{tabularx}
\end{table}

%% file: sections/appendix_c_speech_corpus.tex
\section{Synthetic Speech Corpus Details}
\label{sec:tts-processing}
The synthetic speech corpus described in \Cref{sec:speech-data} contains 148,611 conversations with 238,845 user turns, totaling 1,058.02 hours after quality control. We describe how we selected reference voices, evaluated the synthesis systems, and varied acoustic conditions.

\subsection{Reference Voices}
The reference pool contains 5,447 Chinese and 8 English voices. In-house recordings provide 5,291 references. The remaining references come from CN-Celeb (100)~\citep{fan2019cnceleb}, AISHELL-4 (20)~\citep{fu2021aishell4}, 3D-Speaker (3)~\citep{zheng20233dspeaker}, CosyVoice (1), and VoxCPM2 Voice Design (40)~\citep{zhou2026voxcpm2}.

We assigned each conversation a reference voice in the language of the user turns and synthesized mono audio at 24~kHz. In the final corpus, 148,489 of the 148,611 conversations use a single voice throughout. The median number of turns per reference voice is 43.

\subsection{Comparison of Speech Synthesis Systems}
We initially assigned each conversation to CosyVoice2-0.5B~\citep{du2024cosyvoice2}, VoxCPM2~\citep{zhou2026voxcpm2}, or Qwen3-TTS-12Hz-1.7B-Base~\citep{hu2026qwen3tts}. \Cref{tab:tts-backends} reports the initial allocation and a separate comparison using the same 40 designed voices across all three systems.

\lead{Designed voices}
For each voice, we used a fixed sentence in Mandarin or English and generated one clip with CosyVoice2 and two each with VoxCPM2 and Qwen3-TTS. We measured speaker similarity using the cosine similarity between ECAPA-TDNN embeddings~\citep{desplanques2020ecapa}, estimated pitch with pYIN~\citep{mauch2014pyin}, and compared speaking rates with the reference recordings. CosyVoice2 produced the highest mean speaker similarity and the smallest mean absolute pitch shift. VoxCPM2 produced the largest pitch shift, and Qwen3-TTS had the highest median speaking-rate ratio (\Cref{fig:acoustics}). After normalization, ASR transcripts matched the source text for 199 of the 200 clips.

\begin{table}[!htb]
\centering
\caption{Initial allocation of conversations to synthesis systems and results on 200 clips from the same 40 designed voices. We report mean speaker cosine similarity, mean absolute pitch shift in semitones, and the median ratio of synthesized to reference speaking rate.}
\label{tab:tts-backends}
\small
\setlength{\tabcolsep}{5pt}
\begin{tabular*}{\linewidth}{@{\extracolsep{\fill}}lrrrrrr@{}}
\toprule
& \multicolumn{2}{c}{Corpus} & \multicolumn{4}{c}{Matched comparison} \\
\cmidrule(lr){2-3}\cmidrule(l){4-7}
System & Conversations & Share & Outputs & Cosine & Pitch shift & Rate ratio \\
\midrule
CosyVoice2 & 74,306 & 50.0\% & 40 & 0.8660 & 0.776 & 1.006 \\
VoxCPM2    & 59,444 & 40.0\% & 80 & 0.7907 & 1.325 & 1.036 \\
Qwen3-TTS  & 14,861 & 10.0\% & 80 & 0.8375 & 1.064 & 1.069 \\
\bottomrule
\end{tabular*}
\end{table}

\input{figures/acoustics}
\FloatBarrier

\lead{Recorded voices}
We also evaluated synthesis from recorded references (\Cref{tab:voiceaudit}). For each system, we synthesized a fixed text using 20 AISHELL-4 references and measured speaker similarity, clip duration, and character error rate (CER). For another 300 clips per system, we ranked the 5,447 Chinese references by speaker similarity to each synthesized clip. The top-1 and top-5 counts indicate how often the original in-house reference ranked first or among the top five, respectively.

\begin{table}[!htb]
\centering
\caption{Speaker similarity and ASR accuracy for 20 AISHELL-4 references per system, and retrieval of the original voice for 300 in-house clips per system.}
\label{tab:voiceaudit}
\small
\begin{tabularx}{\linewidth}{@{}Yrrrrrr@{}}
\toprule
& \multicolumn{3}{c}{AISHELL-4 means} & \multicolumn{3}{c}{In-house reference retrieval} \\
\cmidrule(lr){2-4}\cmidrule(l){5-7}
System & Cosine & Seconds & CER & Median cosine & Top 1 & Top 5 \\
\midrule
CosyVoice2 & 0.7301 & 4.696 & 0.25\% & 0.5644 & 187/300 & 225/300 \\
VoxCPM2 & 0.6124 & 4.176 & 0.00\% & 0.4756 & 124/300 & 168/300 \\
Qwen3-TTS & 0.6558 & 4.204 & 1.25\% & 0.5010 & 151/300 & 195/300 \\
\bottomrule
\end{tabularx}
\end{table}

\subsection{Acoustic Augmentation and Quality Control}
\Cref{tab:tts-scenes} summarizes the six acoustic conditions. We assigned one condition per conversation and applied it to all user turns. For reverberation, we convolved speech with room impulse responses (RIRs) sampled from 180 simulated responses in \href{https://openslr.org/28/}{OpenSLR 28}~\citep{ko2017rir}. The device simulation included 3~dB volume fluctuations, one or two mechanical transients lasting 30--150~ms each, and soft clipping at $-6$~dBFS. In the combined condition, we also simulated packet loss by zeroing 20~ms frames with probability 0.15 and introducing bursts of two to five lost frames with probability 0.01.

\begin{table}[!htb]
\centering
\caption{Acoustic conditions assigned to the 148,611 synthetic conversations. The six conditions are mutually exclusive.}
\label{tab:tts-scenes}
\small
\setlength{\tabcolsep}{4pt}
\begin{tabularx}{\linewidth}{@{}lrrrY@{}}
\toprule
Condition & Conversations & Share & Turns & Processing \\
\midrule
Unmodified & 104,028 & 70.0\% & 167,177 & Clean synthesis \\
Light reverb & 11,146 & 7.5\% & 17,842 & Small/medium room, 35\% wet, 1~s RIR limit \\
Strong reverb & 7,431 & 5.0\% & 12,020 & Large room, 70\% wet, 2~s RIR limit \\
Noise only & 11,146 & 7.5\% & 18,016 & Additive noise at 10--20~dB SNR \\
Device only & 7,430 & 5.0\% & 12,005 & Gain swing, transients, soft clipping \\
Combined & 7,430 & 5.0\% & 11,785 & Strong reverb, noise, device effects, frame loss \\
\bottomrule
\end{tabularx}
\end{table}

\lead{Background noise}
The noise-only and combined conditions account for 29,801 user turns. Of these, 23,841 (80\%) use in-house noise, 4,172 (14\%) use FSD50K~\citep{fonseca2022fsd50k} clips without speech or music, and 1,788 (6\%) use CHiME-5~\citep{barker2018chime5} clips. The in-house pool contains 269 nonspeech excerpts and 748 residual clips obtained by removing speech with DTLN~\citep{westhausen2020dtln}. We screened these clips using Silero VAD, WebRTC VAD, and YAMNet.

For each mixture, we sampled a target signal-to-noise ratio $s$ uniformly from 10 to 20~dB~\citep{sun2018aurora}. Given speech $x$ and noise $n$, we scaled the noise by $g=\mathrm{RMS}_{\mathrm{active}}(x)/(10^{s/20}\,\mathrm{RMS}(n))$ and normalized the peak of $x+gn$ to $-1$~dBFS.

\lead{Quality control}
We screened the synthesized turns for near-silence, transcription errors, repetition, and unintended reproduction of reference speech. Flagged turns were resynthesized with CosyVoice2 using the original acoustic conditions. In the final corpus, 75,106 conversations use CosyVoice2, 59,196 use VoxCPM2, 14,288 use Qwen3-TTS, and 21 contain turns from more than one system.

%% file: figures/acoustics.tex
\begin{figure}[!htb]
\centering
\begin{tikzpicture}[x=1cm,y=.78cm,text=Ink,font=\chartfont]
\foreach \y/\name in {3/CosyVoice2,2/VoxCPM2,1/Qwen3-TTS}{\node[anchor=east] at (0,\y){\name};}
\node[font=\chartfont\bfseries] at (2.0949999999999998,4){Voice cosine};
\draw[MMBorder] (0.250,.5)--(0.250,3.52);\node[font=\chartsmall] at (0.250,.15){0.7};
\draw[MMBorder] (2.095,.5)--(2.095,3.52);\node[font=\chartsmall] at (2.095,.15){0.82};
\draw[MMBorder] (3.940,.5)--(3.940,3.52);\node[font=\chartsmall] at (3.940,.15){0.94};
\draw[Sea,thick] (1.889,3)--(3.506,3) (1.889,2.9)--(1.889,3.1) (3.506,2.9)--(3.506,3.1);
\draw[draw=Sea,fill=Sea!18] (2.466,2.78) rectangle (3.294,3.22);
\draw[Sea,line width=1.45pt] (3.008,2.78)--(3.008,3.22);
\draw[Rust,thick] (0.487,2)--(2.962,2) (0.487,1.9)--(0.487,2.1) (2.962,1.9)--(2.962,2.1);
\draw[draw=Rust,fill=Rust!18] (1.171,1.78) rectangle (2.512,2.22);
\draw[Rust,line width=1.45pt] (1.811,1.78)--(1.811,2.22);
\draw[Sky,thick] (1.366,1)--(3.124,1) (1.366,0.9)--(1.366,1.1) (3.124,0.9)--(3.124,1.1);
\draw[draw=Sky,fill=Sky!18] (1.958,0.78) rectangle (2.893,1.22);
\draw[Sky,line width=1.45pt] (2.541,0.78)--(2.541,1.22);
\node[font=\chartfont\bfseries] at (6.515,4){Pitch shift (st)};
\draw[MMBorder] (4.670,.5)--(4.670,3.52);\node[font=\chartsmall] at (4.670,.15){0};
\draw[MMBorder] (6.515,.5)--(6.515,3.52);\node[font=\chartsmall] at (6.515,.15){1.5};
\draw[MMBorder] (8.360,.5)--(8.360,3.52);\node[font=\chartsmall] at (8.360,.15){3};
\draw[Sea,thick] (4.793,3)--(7.081,3) (4.793,2.9)--(4.793,3.1) (7.081,2.9)--(7.081,3.1);
\draw[draw=Sea,fill=Sea!18] (5.024,2.78) rectangle (5.654,3.22);
\draw[Sea,line width=1.45pt] (5.223,2.78)--(5.223,3.22);
\draw[Rust,thick] (4.793,2)--(7.911,2) (4.793,1.9)--(4.793,2.1) (7.911,1.9)--(7.911,2.1);
\draw[draw=Rust,fill=Rust!18] (5.131,1.78) rectangle (6.638,2.22);
\draw[Rust,line width=1.45pt] (5.777,1.78)--(5.777,2.22);
\draw[Sky,thick] (5.027,1)--(7.499,1) (5.027,0.9)--(5.027,1.1) (7.499,0.9)--(7.499,1.1);
\draw[draw=Sky,fill=Sky!18] (5.162,0.78) rectangle (6.423,1.22);
\draw[Sky,line width=1.45pt] (5.715,0.78)--(5.715,1.22);
\node[font=\chartfont\bfseries] at (10.935,4){Speaking rate ratio};
\draw[MMBorder] (9.090,.5)--(9.090,3.52);\node[font=\chartsmall] at (9.090,.15){0.84};
\draw[MMBorder] (10.935,.5)--(10.935,3.52);\node[font=\chartsmall] at (10.935,.15){1.04};
\draw[MMBorder] (12.780,.5)--(12.780,3.52);\node[font=\chartsmall] at (12.780,.15){1.24};
\draw[Sea,thick] (9.664,3)--(11.797,3) (9.664,2.9)--(9.664,3.1) (11.797,2.9)--(11.797,3.1);
\draw[draw=Sea,fill=Sea!18] (9.968,2.78) rectangle (11.201,3.22);
\draw[Sea,line width=1.45pt] (10.621,2.78)--(10.621,3.22);
\draw[Rust,thick] (9.588,2)--(12.352,2) (9.588,1.9)--(9.588,2.1) (12.352,1.9)--(12.352,2.1);
\draw[draw=Rust,fill=Rust!18] (10.285,1.78) rectangle (11.828,2.22);
\draw[Rust,line width=1.45pt] (10.898,1.78)--(10.898,2.22);
\draw[Sky,thick] (10.029,1)--(12.148,1) (10.029,0.9)--(10.029,1.1) (12.148,0.9)--(12.148,1.1);
\draw[draw=Sky,fill=Sky!18] (10.432,0.78) rectangle (11.800,1.22);
\draw[Sky,line width=1.45pt] (11.198,0.78)--(11.198,1.22);
\end{tikzpicture}
\caption{Variation across matched utterances. Boxes span the 25th to 75th percentiles, vertical marks show medians, and whiskers reach the 10th and 90th percentiles. Pitch shift is absolute and measured in semitones. Each output receives equal weight within its backend.}
\label{fig:acoustics}
\end{figure}
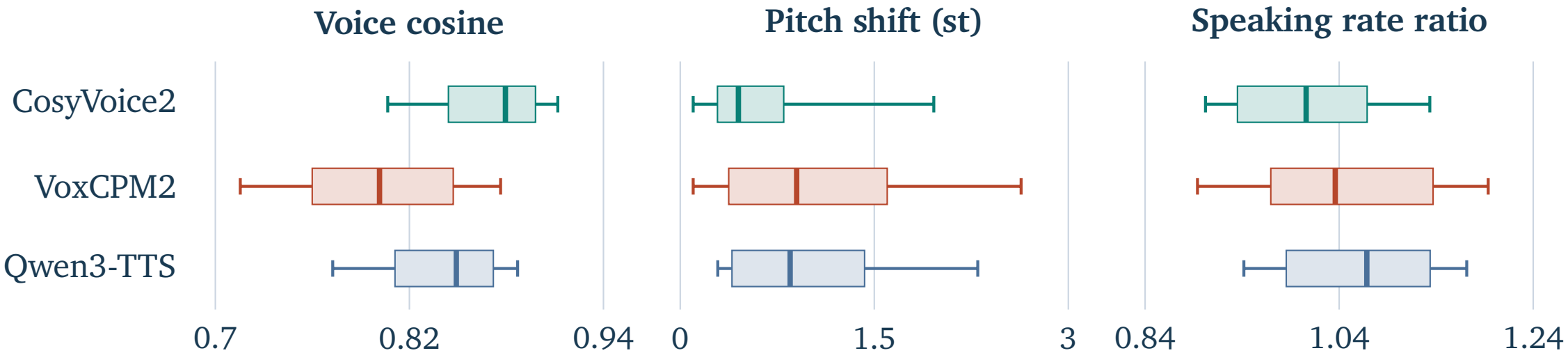

%% file: sections/appendix_e_s2t_metrics.tex
\section{Supplementary Speech Evaluation Results}
\subsection{Internal Benchmark Scoring}
All systems in \Cref{tab:home702} are scored on the same 12,062 requests. We count requests for which an API returned no prediction as incorrect. \emph{Qwen3.8-Omni-Flash-Realtime} blocked 13 multi-turn device control requests. For \emph{MiniCPM-o 5.5 Realtime}, 43 requests failed because of streaming protocol errors and six were blocked by content policies.

\subsection{Public Speech Benchmarks}
\label{sec:diag702}
\Cref{tab:public_extra702} reports seven additional measures across five public benchmarks. We use the available training split of \emph{Speech-CMMLU} for diagnostic purposes. On \emph{VCB-Bench}, the variant and control sets each contain 1,602 transcription tasks. Character error rates (CERs) can exceed 100\% when insertions, substitutions, and deletions together outnumber the reference characters.

\begin{table}[H]\centering
\caption{Additional speech benchmark results (\%, 17,815 task instances). Model abbreviations follow \Cref{tab:public702}. Bold indicates the best score in each row. Lower CER is better. Dashes indicate unavailable full-split scores.}
\label{tab:public_extra702}
\fontsize{8.5}{10.1}\selectfont\setlength{\tabcolsep}{3.6pt}
\begin{tabularx}{\linewidth}{@{}Ylrrrrrr@{}}
\toprule
Task & Metric & $n$ & Mini & Fun & Step & Omni & \textbf{T-Audio}\\\midrule
MAC-SLU ZH & Seq. & 1,151 & 3.21 & 3.04 & 4.00 & \textbf{8.60} & 5.13\\
MSU EN & Acc. & 1,421 & 49.75 & 55.45 & 51.51 & 55.17 & \textbf{61.58}\\
Speech-CMMLU ZH & Acc. & 3,159 & 69.23 & 67.96 & 72.46 & \textbf{81.83} & 80.25\\
SpeechMMLU EN & Acc. & 8,549 & 72.08 & 71.41 & 68.28 & \textbf{79.54} & 78.25\\
VCB variant ZH & CER$\downarrow$ & 1,602 & --- & 107.76 & 86.66 & 74.98 & \textbf{7.71}\\
VCB control ZH & CER$\downarrow$ & 1,602 & --- & 165.66 & 131.55 & 123.96 & \textbf{15.95}\\
VCB dialogue ZH & Acc. & 331 & 70.09 & 78.85 & 77.95 & \textbf{83.38} & 80.66\\
\bottomrule
\end{tabularx}
\noteunder{VCB denotes VCB-Bench and Seq.\ denotes ordered sentence match. For Mini, we report transcription scores only on the two 522-item environment subsets in \Cref{tab:extra702}.}
\end{table}

\Cref{tab:extra702} breaks down performance by scoring criterion and subset. On \emph{Audio2Tool}, equal question weighting gives each question the same weight regardless of the number of recordings. The three single-call rows require exact argument matches, whereas the candidate-count rows compare tool names and call counts.

The choice of metric matters for \emph{T-Audio}. On the 950 English \emph{SpeechFCEval} requests, it scores 97.37\% for tool names and counts, dropping to 78.74\% when arguments must also match (\Cref{tab:public702}).

\begin{table}[H]\centering
\caption{Scores by metric and subset (\%). The rows reuse examples from the corresponding benchmarks. The irrelevant and safety rows report the percentage of requests for which the model makes no tool call. Lower WER and CER are better.}
\label{tab:extra702}
\fontsize{8.5}{9.1}\selectfont\setlength{\tabcolsep}{3.4pt}
\begin{tabularx}{\linewidth}{@{}Yrrrrrr@{}}\toprule
Diagnostic & $n$ & Mini & Fun & Step & Omni & \textbf{T-Audio}\\\midrule
Audio2Tool, equal question weights & 16,843 & 45.53 & 90.86 & 93.06 & 91.35 & 89.87\\
Audio2Tool, single call & 21,407 & 22.78 & 51.09 & 48.57 & 54.42 & 40.99\\
Audio2Tool, nonempty arguments & 15,585 & 27.97 & 58.61 & 55.56 & 53.80 & 44.49\\
Audio2Tool, nonempty, no remapping & 14,851 & 28.39 & 58.61 & 55.04 & 52.95 & 44.39\\
Audio2Tool, one candidate & 25,659 & 35.94 & 90.26 & 94.03 & 91.27 & 89.96\\
Audio2Tool, multiple candidates & 5,074 & 80.51 & 92.85 & 89.59 & 91.62 & 89.30\\
\addlinespace[3pt]
BFCL v3 Audio, names & 1,240 & 39.68 & 91.53 & 75.89 & 92.98 & 89.19\\
BFCL v3 Audio, irrelevant & 240 & 87.50 & 67.08 & 0.00 & 85.00 & 82.50\\
Contact ZH single, action & 771 & 48.77 & 68.22 & 76.26 & 73.54 & 70.17\\
Contact mixed multi, names & 319 & 39.18 & 93.10 & 95.30 & 86.21 & 92.16\\
Contact mixed single, action & 291 & 63.92 & 78.01 & 82.13 & 71.48 & 72.85\\
Contact EN multi, names & 473 & 17.55 & 93.02 & 100.00 & 95.56 & 98.31\\
Contact EN single, action & 438 & 41.32 & 54.79 & 68.26 & 67.35 & 69.86\\
\addlinespace[3pt]
LibriSpeech clean, WER & 2,620 & 1.75 & 4.26 & 1.57 & 1.36 & 2.17\\
LibriSpeech other, WER & 2,939 & 4.30 & 8.10 & 3.50 & 2.72 & 3.97\\
MAC-SLU, intent & 1,151 & 41.09 & 59.95 & 35.10 & 63.08 & 47.78\\
MAC-SLU, slot F1 & 1,151 & 34.24 & 35.10 & 31.56 & 46.43 & 35.72\\
MSU, verified & 1,078 & 50.65 & 55.94 & 51.67 & 55.10 & 61.60\\
SLURP, entity micro-F1 & 13,078 & 14.30 & 23.99 & 18.90 & 27.85 & 25.07\\
SLURP, joint intent and entities & 13,078 & 8.60 & 9.84 & 13.71 & 25.18 & 23.20\\
\addlinespace[3pt]
SpeechFCEval EN, names & 950 & 25.26 & 98.32 & 96.95 & 96.63 & 97.37\\
StepEval, positive exact calls & 732 & 43.03 & 44.81 & 29.64 & 51.37 & 45.08\\
VCB variant, environment CER & 522 & 36.06 & 187.21 & 141.30 & 127.99 & 10.32\\
VCB control, environment CER & 522 & 1.32 & 198.25 & 174.65 & 157.54 & 12.81\\
\addlinespace[3pt]
VoiceAgentBench, names & 1,845 & 38.16 & 84.93 & 76.15 & 83.14 & 87.32\\
VoiceAgentBench, positive calls & 1,591 & 15.71 & 43.75 & 36.08 & 43.75 & 44.00\\
VoiceAgentBench, positive names & 1,591 & 29.04 & 91.26 & 87.93 & 90.63 & 91.95\\
VoiceAgentBench, safety & 254 & 95.28 & 45.28 & 2.36 & 36.22 & 58.27\\
Voices EN, real WER & 750 & 7.80 & 13.07 & 11.51 & 4.77 & 6.08\\
Voices EN, simulated WER & 1,750 & 13.36 & 21.25 & 16.01 & 8.37 & 10.86\\
\bottomrule\end{tabularx}
\noteunder{\textbf{Contact single-turn.} For all five models and all three language groups in \Cref{tab:public702}, we use OpenCC to convert Chinese names in \texttt{resolve} predictions and the directory to simplified Chinese. Exact full-name matches are replaced with English display names before all fields are compared. Without name normalization, ZH scores (Mini, Fun, Step, Omni, T-Audio) are 18.81, 27.11, 13.23, 54.35, and 39.82\%, respectively.\\
\textbf{MiniCPM-o 4.5.} LibriSpeech, Voices, and VCB CER results use the official ASR prompt with \texttt{use\_tts\_template=True}. Before stripping trailing JSON metadata (\texttt{||\{...\}} or \texttt{|||\{...\}}), the Chinese CER and English WER on Voices are 12.20\% and 44.68\%, respectively.}
\end{table}

\subsection{Latency and Throughput}
\label{sec:serving702}
\lead{Chinese tool calls}
To compare decoding time for the same output, we selected requests from \Cref{tab:speed702} for which \emph{T-Audio} and the cascade returned identical tool calls with the same number of output tokens. Of the 1,024 requests at each concurrency level, 596 met these criteria at $C=32$ and 575 at $C=64$. Without speculative decoding, the interval from the first visible token to the end of generation (E2E $-$ TTFT) was longer for \emph{T-Audio} on 580 of the 596 matched requests at $C=32$ and 538 of the 575 at $C=64$.

\lead{English transcription}
In a separate experiment, we compared the two systems on 2,138 English clips from \emph{Voices-in-the-Wild}. The cascade used Qwen3-ASR-1.7B for transcription and Qwen3-30B-A3B-Instruct-2507 for text post-processing. Both systems ran on a single GPU with vLLM~0.27.1, BF16, CUDA graphs, and a 256-token output limit. We sent 16~kHz PCM16 audio over local HTTP and used two runs of 512 clips at each concurrency level.

Median time to first token was lower for \emph{T-Audio} in all five settings. At $C=64$, median TTFT was 202.76\,ms for \emph{T-Audio} and 593.99\,ms for the cascade. However, median end-to-end latency was higher for \emph{T-Audio} (1,178.2 vs.\ 893.1\,ms), and throughput was lower (47.20 vs.\ 69.39 requests/s).

After Whisper English text normalization, the reference transcripts contained 38,576 words. \emph{T-Audio} made 3,902 word errors (10.12\% WER), compared with 3,055 (7.92\%) for the cascade. Four \emph{T-Audio} outputs and one cascade output reached the token limit.

%% file: sections/05_ablations.tex
\section{Text-Only Experiments on Tool Use}
\label{sec:ablations}
We study how variation in tool schemas and operating rules, supervision after tool execution, and the mix of tasks affect tool use (\Cref{sec:data-construction}). We provide user requests as text and fine-tune \emph{Gemma-4-26B-A4B-it} under 17 training configurations. \Cref{tab:suites} summarizes the benchmarks. \Cref{sec:repro} describes the training and evaluation protocols and \Cref{tab:steps} lists the configurations.

\begin{table}[!htb]
\centering
\caption{Text benchmarks for the controlled experiments in Sections~\ref{sec:ablation-co-train}--\ref{sec:ablation-calibration}.}
\label{tab:suites}
\small
\begin{tabularx}{\linewidth}{@{}lL{3.1cm}Y@{}}
\toprule
Benchmark & Items & What it tests \\
\midrule
Sim-172 & 172 & Explicit operating rules, tool results, and device state. \\
Causal-600 & 600 ($3\times 200$) & Unseen devices (C1), hidden state (C2), and rule or error changes (C3). \\
ContractShift & 720 ($180\times 4$) & Each scenario tested across grouped (T1), nested (U1), remapped (U2), and locked (U3) tool formats. \\
\midrule
IoT-Bench v1 & 3,539 & Single-turn smart-home commands. \\
IoT-Bench v2 & 1,390 (2,533 turns) & Multi-turn single-device control (episodes / turns). \\
IoT-Bench v3 & 1,586 & Multi-room control across 25 unseen homes. \\
\midrule
BFCL v4 & 4,441 & General tool calling, irrelevant-tool refusal, and multi-turn calls. \\
IFEval & 541 & Instruction following without tools. \\
\bottomrule
\end{tabularx}
\end{table}

\subsection{Tool Schemas and Operating Rules}
\label{sec:ablation-co-train}
\label{sec:ablation-rules}
\lead{Transfer across interfaces}
\emph{ContractShift} presents each of 180 scenarios in four formats. For example, one interface groups operations into a single tool, while another requires a nested argument object. Overall accuracy counts each of the 720 instances separately. The \emph{All four} score counts a scenario as correct only if the model succeeds in every format.

Training on a single platform interface (\emph{Fixed-IoT}) yields 92.4\% accuracy on multi-room requests in \emph{IoT-Bench v3} but only 1.1\% on \emph{ContractShift} (\Cref{tab:ladder}). The \emph{Appliance} mixture includes multiple tool formats, simulated interactions, open-domain tool calls, and intent classification. It scores 79.4\% and 96.9\% on the two benchmarks, respectively. Combining the two sources (\emph{Unified}) preserves performance on both, with 92.5\% on \emph{IoT-Bench v3} and 96.7\% on \emph{ContractShift}.

\begin{table}[!htb]
\centering
\caption{Accuracy on text benchmarks (\%). For \emph{ContractShift}, \emph{Shift} averages U1--U3 and \emph{All four} requires all four variants of a scenario to pass. IoT-Bench v2 E2E measures episode success. Bold marks the best fine-tuned result in each column.}
\label{tab:ladder}
\small
\begin{tabularx}{\linewidth}{@{}Yrrrrrr@{}}
\toprule
 & \multicolumn{3}{c}{ContractShift} & & \multicolumn{2}{c}{IoT-Bench} \\
\cmidrule(lr){2-4}\cmidrule(l){6-7}
Configuration & Overall & Shift & All four & Sim-172 & v2 E2E & v3 \\
\midrule
Base, reasoning & 97.5 & 97.4 & 91.1 & 47.7 & 92.4 & 94.6 \\
Base, direct & 85.4 & 81.3 & 45.0 & 58.1 & 85.1 & 85.1 \\
\midrule
\rowcolor{MMCoralLight}Clone & 72.8 & 69.3 & 28.9 & 51.2 & 66.7 & 58.5 \\
Static & 88.1 & 84.8 & 53.3 & 64.0 & 60.9 & 65.8 \\
Mono-NoFlips & 90.3 & 87.6 & 63.3 & 61.0 & 74.6 & 71.4 \\
Mono & 92.1 & 90.4 & 72.2 & 72.1 & 71.4 & 71.8 \\
Poly & 85.6 & 82.4 & 46.7 & 73.8 & 71.9 & 71.6 \\
\rowcolor{MMTealLight}Appliance & \textbf{96.9} & \textbf{96.5} & \textbf{88.3} & 74.4 & 72.4 & 79.4 \\
No complex calls & 91.3 & 89.3 & 66.7 & 76.7 & 72.0 & 81.0 \\
Full intent & 83.6 & 79.3 & 41.7 & 73.8 & 76.2 & 83.7 \\
\midrule
\rowcolor{MMCoralLight}Fixed-IoT & 1.1 & 1.3 & 0.0 & 21.5 & 91.4 & 92.4 \\
\rowcolor{MMTealLight}\textbf{Unified} & 96.7 & 96.1 & 87.8 & \textbf{77.9} & \textbf{92.7} & \textbf{92.5} \\
\bottomrule
\end{tabularx}
\end{table}

\lead{Paired examples with contrasting rules}
We compare two single-format datasets of 17,082 examples each. Both include explicit operating rules. Only \emph{Mono} includes pairs where changing one rule changes the correct action for the same request and device state (\Cref{sec:receipts}). Compared with \emph{Mono-NoFlips}, \emph{Mono} improves from 61.0\% to 72.1\% on \emph{Sim-172} and from 63.3\% to 72.2\% on \emph{All four}.

\subsection{Supervision After Tool Execution}
\label{sec:ablation-loops}
To isolate the effect of supervision after tool execution, we compare two training sets of 39,252 examples each (\Cref{tab:budget}). For 18,291 multi-step trajectories, \emph{Open} ends the dialogue after the first batch of tool calls, while \emph{Closed} retains the tool results and subsequent turns. The remaining 20,961 examples are identical.

On \emph{Causal-600}, \emph{Open} solves 6 of 600 cases (1.0\%) and exceeds the three-step tool-call limit in 532 cases. With full trajectories, \emph{Closed} solves 268 cases (44.7\%). Success on \emph{Sim-172} also rises from 30.2\% to 68.0\%.

\begin{table}[!htb]
\centering
\caption{Success rates (\%) with different supervision and training mixtures. Packed tokens are counted per epoch. Bold marks the higher score in the first comparison and the best two-epoch result in the second.}
\label{tab:budget}
\small
\begin{tabularx}{\linewidth}{@{}Yrrrrrrrr@{}}
\toprule
 & & & \multicolumn{3}{c}{IoT-Bench} & & \multicolumn{2}{c}{Causal-600} \\
\cmidrule(lr){4-6}\cmidrule(lr){8-9}
Configuration & Packed & Epochs & v1 & v2 E2E & v3 & Sim-172 & Overall & C2 \\
\midrule
\rowcolor{MMCoralLight}Open & 72.1M & 2.00 & 77.8 & 67.2 & 76.0 & 30.2 & 1.0 & 0.0 \\
\rowcolor{MMTealLight}\textbf{Closed} & 74.5M & 2.00 & \textbf{80.4} & \textbf{71.4} & \textbf{77.7} & \textbf{68.0} & \textbf{44.7} & \textbf{8.5} \\
\midrule
No intent & 70.8M & 2.00 & \textbf{81.2} & \textbf{74.0} & 72.9 & 75.6 & 73.5 & 91.5 \\
No complex calls & 74.8M & 2.00 & 78.9 & 72.0 & \textbf{81.0} & \textbf{76.7} & \textbf{77.7} & 91.5 \\
\rowcolor{MMTealLight}\textbf{Appliance} & 80.1M & 2.00 & 79.6 & 72.4 & 79.4 & 74.4 & 74.2 & \textbf{92.0} \\
\midrule
\rowcolor{MMCoralLight}Full intent & 252.4M & 0.63 & 81.1 & 76.2 & 83.7 & 73.8 & 80.7 & 93.5 \\
\bottomrule
\end{tabularx}
\end{table}

The hidden-state track (C2) requires querying a device before acting. \emph{Closed} succeeds in only 8.5\% of these cases. The broader \emph{Appliance} mixture includes examples that require checking hidden states and handling execution failures. It achieves 92.0\% on C2 but only 50.0\% when rules or tool responses change (C3, \Cref{tab:causal}).

\subsection{Training Data Composition}
\label{sec:ablation-nested}
\label{sec:ablation-calibration}
\lead{Intent classification and training budget}
The 15,000 intent examples in \emph{Appliance} account for 32.2\% of examples but only 0.5\% of supervised tokens (\Cref{tab:token_audit}). Adding these examples to \emph{No intent} raises \emph{IoT-Bench v3} accuracy from 72.9\% to 79.4\%. With all 86,542 intent examples (\emph{Full intent}), the same 153 optimizer updates cover 0.63 epochs, compared with two for \emph{Appliance}. Accuracy increases further to 83.7\% on \emph{IoT-Bench v3}, while it falls from 96.9\% to 83.6\% on \emph{ContractShift}.

\begin{table}[!htbp]
\centering
\caption{Token counts before packing for the two text mixtures. The last two columns give each subset's share of input and supervised tokens in \emph{Appliance}.}
\label{tab:token_audit}
\small
\begin{tabularx}{\linewidth}{@{}Yrrrrr@{}}
\toprule
Subset & Examples & Input (M) & Supervised (M) & Input share & Target share \\
\midrule
Multi-format appliance trajectories & 18,300 & 37.96 & 1.94 & 47.8\% & 54.5\% \\
State queries and error recovery & 9,272 & 27.77 & 0.84 & 34.9\% & 23.5\% \\
Open-domain complex tool calls & 4,051 & 4.77 & 0.77 & 6.0\% & 21.6\% \\
Short intent examples ($\leq 2{,}048$ tokens) & 15,000 & 8.98 & 0.02 & 11.3\% & 0.5\% \\
\midrule
\textbf{Appliance} & \textbf{46,623} & \textbf{79.47} & \textbf{3.57} & \textbf{100.0\%} & \textbf{100.0\%} \\
Fixed-IoT & 17,949 & 54.53 & 2.67 & --- & --- \\
\textbf{Unified} & \textbf{64,572} & \textbf{134.00} & \textbf{6.23} & --- & --- \\
\bottomrule
\end{tabularx}
\end{table}

\lead{Complex tool calls}
The open-domain examples include parallel calls and nested arguments. On the nested interface (U1), adding these 4,051 examples to \emph{No complex calls} improves accuracy from 69.4\% to 92.2\% (\Cref{tab:arms}). On \emph{IoT-Bench v3}, accuracy falls from 81.0\% to 79.4\%.

\lead{When to call a tool}
We vary the fraction of open-domain examples in which none of the available tools is relevant (\Cref{tab:propensity_calibration}). In \emph{Unified}, all 4,051 open-domain examples require a call. In \emph{Unified-Calibrated}, 6.2\% require abstention and the remaining examples balance single and multiple calls. On irrelevant \emph{BFCL v4} prompts, the mean first-token probability of a tool call falls from 75.8\% to 14.8\%, while accuracy in declining irrelevant tools rises from 23.5\% to 82.7\%. The two configurations score equally on the multiple-tool subset (94.5\%).

\begin{table}[!htb]
\centering
\caption{Results with different open-domain mixtures (\%). Percentages in row labels give the share of abstentions among 4,051 open-domain examples. $P(\text{TC})$ is the mean first-token probability of a tool call on irrelevant prompts. Irrel measures correct abstention. NL AST reports non-live abstract syntax tree accuracy, with the multiple-tool subset in parentheses (32K context). Bold marks the best fine-tuned scores.}
\label{tab:propensity_calibration}
\small
\setlength{\tabcolsep}{3.0pt}
\begin{tabularx}{\linewidth}{@{}Yrrrrrrr@{}}
\toprule
 & \multicolumn{4}{c}{BFCL v4} & & & \\
\cmidrule(lr){2-5}
Configuration & $P(\text{TC})\downarrow$ & Irrel & NL AST (Mult.) & Multi-turn & ContractShift & IoT-Bench v3 & IFEval \\
\midrule
Base, direct & 17.4 & 79.8 & 81.9 (88.5) & 41.3 & 85.4 & 85.1 & 88.5 \\
\midrule
\rowcolor{MMCoralLight}Appliance (0.0\%) & 72.4 & 24.8 & 88.5 (94.0) & 8.4 & 96.9 & 79.4 & 85.6 \\
\rowcolor{MMTealLight}Appliance-Calibrated (6.2\%) & 12.9 & 84.4 & 88.3 (92.5) & 27.6 & 96.4 & 80.1 & 87.2 \\
Appliance-PureIrrel (20.7\%) & 9.8 & 86.8 & 86.7 (90.5) & 26.8 & \textbf{97.6} & 80.2 & 87.4 \\
\rowcolor{MMCoralLight}Appliance-HeavyNeg (29.6\%) & \textbf{2.1} & \textbf{95.3} & 66.2 (22.5) & 13.8 & 95.3 & 79.8 & 87.4 \\
\midrule
\rowcolor{MMCoralLight}Unified (0.0\%) & 75.8 & 23.5 & 88.7 (\textbf{94.5}) & 4.0 & 96.7 & 92.5 & 88.2 \\
\rowcolor{MMTealLight}\textbf{Unified-Calibrated (6.2\%)} & 14.8 & 82.7 & \textbf{89.1 (94.5)} & \textbf{37.1} & 97.5 & \textbf{93.3} & \textbf{88.9} \\
\bottomrule
\end{tabularx}
\end{table}

\FloatBarrier
\subsection{Training and Evaluation Protocols}
\label{sec:repro}
\lead{Training}
We fine-tune the language model in BF16 with the vision tower and aligner frozen. Training uses AdamW, a global batch size of 64, and sequence packing to 16,384 tokens. The learning rate increases linearly to $1.2\times10^{-5}$ over the first 5\% of updates and then follows a cosine decay to $10^{-6}$. Only assistant targets contribute to the loss. We mask system prompts, tool schemas, user turns, tool results, and empty reasoning spans.

\begin{table}[!htb]
\centering
\caption{Training configurations for the text experiments. Packed tokens are counted per epoch. All runs use two epochs except \emph{Full intent}, which matches the 153 updates of \emph{Appliance}. Abstention percentages refer to the open-domain subset.}
\label{tab:steps}
\small
\begin{tabularx}{\linewidth}{@{}lrrrY@{}}
\toprule
Configuration & Examples & Packed & Updates & Experimental setup \\
\midrule
Clone & 12,000 & 16.1M & 31 & Same queries repeated across three tool formats \\
Static & 17,082 & 17.6M & 33 & Single grouped-tool format with generic system prompt \\
Mono-NoFlips & 17,082 & 26.1M & 50 & Single format with explicit operating rules, no contrasting rule pairs \\
Mono & 17,082 & 25.9M & 49 & Single format with explicit rules and contrasting rule pairs \\
Poly & 17,082 & 26.9M & 52 & Three flat tool formats assigned to distinct queries \\
\midrule
Open & 39,252 & 72.1M & 138 & 18,291 trajectories end after the first batch of calls \\
Closed & 39,252 & 74.5M & 142 & Matched trajectories retain tool results and later turns \\
\midrule
No intent & 31,623 & 70.8M & 135 & \emph{Appliance} pool without the 15,000 short intent examples \\
No complex calls & 42,572 & 74.8M & 143 & \emph{Appliance} pool without the 4,051 open-domain complex calls \\
Appliance & 46,623 & 80.1M & 153 & Multi-format calls, state queries, open-domain calls (0\% abstentions), and 15k intent examples \\
Appliance-Calibrated & 46,623 & 81.3M & 155 & \emph{Appliance} with balanced positives and 6.2\% irrelevant-tool abstentions \\
Appliance-PureIrrel & 46,623 & 80.8M & 154 & \emph{Appliance} with balanced positives and 20.7\% irrelevant-tool abstentions \\
Appliance-HeavyNeg & 46,623 & 81.0M & 154 & \emph{Appliance} with multi-call-skewed positives and 29.6\% open-domain refusals \\
Full intent & 118,165 & 252.4M & 153 & \emph{Appliance} with all 86,542 intent examples \\
\midrule
Fixed-IoT & 17,949 & 51.1M & 99 & Single-format platform interactions \\
Unified & 64,572 & 131.2M & 250 & \emph{Appliance} combined with \emph{Fixed-IoT} \\
Unified-Calibrated & 64,572 & 132.4M & 253 & \emph{Appliance-Calibrated} combined with \emph{Fixed-IoT} \\
\bottomrule
\end{tabularx}
\end{table}

\lead{Decoding and scoring}
\label{sec:grade}
All fine-tuned configurations and the direct baseline use temperature~0 and a 2,048-token generation limit with explicit reasoning disabled in vLLM~\citep{kwon2023vllm}. The reasoning baseline uses the original instruction-tuned model with explicit reasoning enabled and a 4,096-token limit.

For \emph{IoT-Bench}, we check final device states, call validity, and unintended writes against execution traces. DeepSeek-V4.1-Flash grades open-ended clarification responses at temperature~0. On the nested interface in \emph{ContractShift}, a \texttt{PUT} call fails if its required \texttt{body} field is missing, null, or empty. \Cref{tab:arms,tab:causal} report scores by interface and by task.

For \emph{BFCL v4}~\citep{patil2025bfcl}, we estimate the probability of generating \texttt{<|tool\_call>} as the first token from the top-20 next-token log probabilities and average it across 240 non-live irrelevance prompts. We use the official rule-based verifier for \emph{IFEval}~\citep{zhou2023ifeval}.

\begin{table}[!htbp]
\centering
\caption{ContractShift accuracy (\%) for seen / unseen product IDs, with 90 scenarios per group. Exposure is measured against the two synthetic appliance subsets in \Cref{tab:token_audit}. Bold marks the best fine-tuned average across both groups for each format.}
\label{tab:arms}
\small
\begin{tabularx}{\linewidth}{@{}Yrrrr@{}}
\toprule
Configuration & T1 grouped & U1 nested & U2 remapped & U3 locked \\
\midrule
Base, reasoning & 96.7 / 98.9 & 95.6 / 95.6 & 97.8 / 98.9 & 98.9 / 97.8 \\
Base, direct & 97.8 / 97.8 & 47.8 / 45.6 & 96.7 / 98.9 & 98.9 / 100.0 \\
\midrule
Clone & 80.0 / 86.7 & 36.7 / 34.4 & 90.0 / 93.3 & 75.6 / 85.6 \\
Static & 100.0 / 95.6 & 54.4 / 61.1 & 98.9 / 98.9 & 96.7 / 98.9 \\
Mono-NoFlips & \textbf{97.8 / 98.9} & 65.6 / 65.6 & \textbf{100.0 / 100.0} & 95.6 / 98.9 \\
Mono & 96.7 / 97.8 & 72.2 / 78.9 & 97.8 / 96.7 & 97.8 / 98.9 \\
Poly & 94.4 / 95.6 & 48.9 / 52.2 & 98.9 / 95.6 & 100.0 / 98.9 \\
\rowcolor{MMTealLight}Appliance & \textbf{96.7 / 100.0} & \textbf{91.1 / 93.3} & 96.7 / 97.8 & \textbf{100.0 / 100.0} \\
No complex calls & 96.7 / 97.8 & 73.3 / 65.6 & 100.0 / 98.9 & 98.9 / 98.9 \\
Full intent & 94.4 / 98.9 & 41.1 / 46.7 & 94.4 / 95.6 & 98.9 / 98.9 \\
\midrule
Fixed-IoT & 1.1 / 0.0 & 3.3 / 3.3 & 0.0 / 0.0 & 1.1 / 0.0 \\
\rowcolor{MMTealLight}Unified & \textbf{98.9 / 97.8} & 94.4 / 86.7 & 98.9 / 100.0 & 97.8 / 98.9 \\
\bottomrule
\end{tabularx}
\end{table}

\begin{table}[!htbp]
\centering
\caption{Success rates on \emph{Causal-600} (\%, 200 cases per track). Base uses direct decoding. Bold marks the highest score in each row.}
\label{tab:causal}
\small
\begin{tabularx}{\linewidth}{@{}Yrrrrrr@{}}
\toprule
Track & Base & Static & Poly & Appliance & Fixed-IoT & Unified \\
\midrule
C1 schema transfer & 82.5 & \textbf{83.0} & 81.0 & 80.5 & 0.0 & \cellcolor{MMTealLight}79.0 \\
C2 hidden state & 89.0 & 77.5 & 76.5 & 92.0 & 0.0 & \cellcolor{MMTealLight}\textbf{93.5} \\
C3 changed rules or responses & 32.0 & 43.0 & 44.5 & 50.0 & 3.0 & \cellcolor{MMTealLight}\textbf{52.5} \\
\midrule
Overall & 67.8 & 67.8 & 67.3 & 74.2 & 1.0 & \cellcolor{MMTealLight}\textbf{75.0} \\
\bottomrule
\end{tabularx}
\end{table}

\subsection{Overlap Between Training and Test Devices}
\label{sec:text-suites}
We compare test devices with those in the two synthetic appliance subsets of \Cref{tab:token_audit}. No product ID in \emph{Causal-600} or the unseen half of \emph{ContractShift} occurs in these subsets. However, a different product can expose the same set of device functions. Such matches account for 325 of 600 cases in \emph{Causal-600} and 35 of 90 unseen scenarios in \emph{ContractShift} (\Cref{tab:exposure}).

\begin{table}[!htbp]\centering
\caption{Overlap with the two synthetic appliance subsets in \Cref{tab:token_audit}. The last three columns count test cases with a matching product ID, an identical function set (including exact ID matches), or an identical user request.}
\label{tab:exposure}\small
\setlength{\tabcolsep}{7pt}
\begin{tabular*}{\linewidth}{@{\extracolsep{\fill}}lrrrrrr@{}}
\toprule
Suite & Units & IDs & Categories & Same ID & Family & Request\\
\midrule
Sim-172 & 172 & 41 & 17 & 33 & 132 & 0\\
Causal-600 & 600 & 79 & 53 & 0 & 325 & 4\\
ContractShift, seen & 90 & 48 & 26 & 90 & 90 & 0\\
ContractShift, unseen & 90 & 47 & 47 & 0 & 35 & 0\\
\bottomrule
\end{tabular*}\end{table}

After excluding products with a matching function set, 275 cases remain in \emph{Causal-600}. The direct baseline solves 208, \emph{Appliance} solves 225, and \emph{Unified} solves 228. On the 55 remaining nested-interface scenarios, \emph{Appliance} solves 53, compared with 26 for the direct baseline and 47 for \emph{Unified} (\Cref{tab:family}).

\begin{table}[!htbp]\centering
\caption{Correct predictions among cases whose function sets are absent from both synthetic appliance subsets. Bold marks the best result in each row.}
\label{tab:family}\small
\setlength{\tabcolsep}{9pt}
\begin{tabular*}{\linewidth}{@{\extracolsep{\fill}}lrrrr@{}}
\toprule
Test & Products & Base, direct & Appliance & Unified\\
\midrule
Sim-172 & 11 & 26/40 & 26/40 & \textbf{30/40} \\
Causal-600 & 39 & 208/275 & 225/275 & \textbf{228/275} \\
Nested gateway (U1) & 29 & 26/55 & \textbf{53/55} & 47/55 \\
\bottomrule
\end{tabular*}\end{table}

%% file: main.bbl
\begin{thebibliography}{62}
\providecommand{\natexlab}[1]{#1}
\providecommand{\url}[1]{\texttt{#1}}
\expandafter\ifx\csname urlstyle\endcsname\relax
  \providecommand{\doi}[1]{doi: #1}\else
  \providecommand{\doi}{doi: \begingroup \urlstyle{rm}\Url}\fi

\bibitem[acon96(2025)]{acon2025homellm}
acon96.
\newblock {Home Assistant Requests V2} dataset.
\newblock
  \url{https://huggingface.co/datasets/acon96/Home-Assistant-Requests-V2},
  2025.

\bibitem[Barker et~al.(2018)Barker, Watanabe, Vincent, and
  Trmal]{barker2018chime5}
Jon Barker, Shinji Watanabe, Emmanuel Vincent, and Jan Trmal.
\newblock \href{https://doi.org/10.21437/Interspeech.2018-1768}{The fifth
  {CHiME} speech separation and recognition challenge: Dataset, task and
  baselines}.
\newblock In \emph{Interspeech}, pages 1561--1565, 2018.

\bibitem[Burkhardt et~al.(2023)Burkhardt, Wagner, Wierstorf, Eyben, and
  Schuller]{burkhardt2023age}
Felix Burkhardt, Johannes Wagner, Hagen Wierstorf, Florian Eyben, and Bj{\"o}rn
  Schuller.
\newblock \href{https://arxiv.org/abs/2306.16962}{Speech-based age and gender
  prediction with transformers}.
\newblock In \emph{15th ITG Conference on Speech Communication}, 2023.

\bibitem[Chen et~al.(2026)Chen, Yue, Zhang, Gao, Tan, and
  Li]{chen2026voicebench}
Yiming Chen, Xianghu Yue, Chen Zhang, Xiaoxue Gao, Robby~T. Tan, and Haizhou
  Li.
\newblock \href{https://aclanthology.org/2026.tacl-1.18/}{{VoiceBench}:
  Benchmarking {LLM}-based voice assistants}.
\newblock \emph{Transactions of the Association for Computational Linguistics},
  14:\penalty0 378--398, 2026.

\bibitem[Chen et~al.(2024)Chen, Niu, Ma, Deng, Wang, Zhao, Yu, and
  Chen]{chen2024f5tts}
Yushen Chen, Zhikang Niu, Ziyang Ma, et~al.
\newblock \href{https://arxiv.org/abs/2410.06885}{{F5-TTS}: A fairytaler that
  fakes fluent and faithful speech with flow matching}.
\newblock \emph{arXiv preprint arXiv:2410.06885}, 2024.

\bibitem[Chu et~al.(2024)Chu, Xu, Yang, Wei, Wei, Guo, Leng, Lv, He, Lin, Zhou,
  and Zhou]{chu2024qwen2audio}
Yunfei Chu, Jin Xu, Qian Yang, et~al.
\newblock \href{https://arxiv.org/abs/2407.10759}{{Qwen2-Audio Technical
  Report}}.
\newblock \emph{arXiv preprint arXiv:2407.10759}, 2024.

\bibitem[D{\'e}fossez et~al.(2024)D{\'e}fossez, Mazar{\'e}, Orsini, Royer,
  P{\'e}rez, J{\'e}gou, Grave, and Zeghidour]{defossez2024moshi}
Alexandre D{\'e}fossez, Laurent Mazar{\'e}, Manu Orsini, et~al.
\newblock \href{https://arxiv.org/abs/2410.00037}{Moshi: a speech-text
  foundation model for real-time dialogue}.
\newblock \emph{arXiv preprint arXiv:2410.00037}, 2024.

\bibitem[Desplanques et~al.(2020)Desplanques, Thienpondt, and
  Demuynck]{desplanques2020ecapa}
Brecht Desplanques, Jenthe Thienpondt, and Kris Demuynck.
\newblock \href{https://doi.org/10.21437/Interspeech.2020-2650}{{ECAPA-TDNN}:
  Emphasized channel attention, propagation and aggregation in {TDNN} based
  speaker verification}.
\newblock In \emph{Interspeech}, pages 3830--3834, 2020.

\bibitem[Du et~al.(2024{\natexlab{a}})Du, Chen, Zhang, Hu, Lu, Yang, Hu, Zheng,
  Gu, Ma, Gao, and Yan]{du2024cosyvoice}
Zhihao Du, Qian Chen, Shiliang Zhang, et~al.
\newblock \href{https://arxiv.org/abs/2407.05407}{{CosyVoice}: A scalable
  multilingual zero-shot text-to-speech synthesizer based on supervised
  semantic tokens}.
\newblock \emph{arXiv preprint arXiv:2407.05407}, 2024{\natexlab{a}}.

\bibitem[Du et~al.(2024{\natexlab{b}})Du, Wang, Chen, Shi, Lv, Zhao, Gao, Yang,
  Gao, Wang, Yu, Liu, Sheng, Gu, Deng, Wang, Zhang, Yan, and
  Zhou]{du2024cosyvoice2}
Zhihao Du, Yuxuan Wang, Qian Chen, et~al.
\newblock \href{https://arxiv.org/abs/2412.10117}{{CosyVoice 2: Scalable
  Streaming Speech Synthesis with Large Language Models}}.
\newblock \emph{arXiv preprint arXiv:2412.10117}, 2024{\natexlab{b}}.

\bibitem[Erdogan et~al.(2024)Erdogan, Lee, Jha, Kim, Tabrizi, Moon, Hooper,
  Anumanchipalli, Keutzer, and Gholami]{erdogan2024tinyagent}
Lutfi~Eren Erdogan, Nicholas Lee, Siddharth Jha, et~al.
\newblock \href{https://arxiv.org/abs/2409.00608}{{TinyAgent}: Function calling
  at the edge}.
\newblock \emph{arXiv preprint arXiv:2409.00608}, 2024.

\bibitem[Fan et~al.(2019)Fan, Kang, Li, Li, Chen, Cheng, Zhang, Zhou, Cai, and
  Wang]{fan2019cnceleb}
Yue Fan, Jiawen Kang, Lantian Li, et~al.
\newblock \href{https://arxiv.org/abs/1911.01799}{{CN-CELEB: a challenging
  Chinese speaker recognition dataset}}.
\newblock \emph{arXiv preprint arXiv:1911.01799}, 2019.

\bibitem[Fan et~al.(2026)Fan, Li, Shivakumar, Huang, Luo, Maruf, Bulyko, Liu, and Ren]{fan2026speechgym}
Jiajun Fan, Jingyuan Li, Prashanth Gurunath Shivakumar, et~al.
\newblock \href{https://arxiv.org/abs/2608.26432}{{SpeechGym}: An audio-native gym for training voice agents via reinforcement learning}.
\newblock \emph{arXiv preprint arXiv:2608.26432}, 2026.

\bibitem[Fonseca et~al.(2022)Fonseca, Favory, Pons, Font, and
  Serra]{fonseca2022fsd50k}
Eduardo Fonseca, Xavier Favory, Jordi Pons, Frederic Font, and Xavier Serra.
\newblock \href{https://doi.org/10.1109/TASLP.2021.3133208}{{FSD50K}: An open
  dataset of human-labeled sound events}.
\newblock \emph{IEEE/ACM Transactions on Audio, Speech, and Language
  Processing}, 30:\penalty0 829--852, 2022.

\bibitem[Fu et~al.(2021)Fu, Cheng, Lv, Jv, Kong, Chen, Hu, Xie, Wu, Bu, Xu, Du,
  and Chen]{fu2021aishell4}
Yihui Fu, Luyao Cheng, Shubo Lv, et~al.
\newblock \href{https://arxiv.org/abs/2104.03603}{{AISHELL-4: An Open Source
  Dataset for Speech Enhancement, Separation, Recognition and Speaker
  Diarization in Conference Scenario}}.
\newblock \emph{arXiv preprint arXiv:2104.03603}, 2021.

\bibitem[Hu et~al.(2026)Hu, Zhu, He, Guo, Zhang, Wang, Guo, Jiang, Hao, Guo,
  Zhang, Zhang, Yang, Xu, Zhou, and Lin]{hu2026qwen3tts}
Hangrui Hu, Xinfa Zhu, Ting He, et~al.
\newblock \href{https://arxiv.org/abs/2601.15621}{{Qwen3-TTS Technical
  Report}}.
\newblock \emph{arXiv preprint arXiv:2601.15621}, 2026.

\bibitem[Jain et~al.(2025)Jain, Shukla, Rajeev, Kulkarni, Khatri, and Agarwal]{jain2025voiceagentbench}
Dhruv Jain, Harshit Shukla, Gautam Rajeev, et~al.
\newblock \href{https://arxiv.org/abs/2510.07978}{{VoiceAgentBench}: Are voice assistants ready for agentic tasks?}
\newblock \emph{arXiv preprint arXiv:2510.07978}, 2025.

\bibitem[Kaushik et~al.(2020)Kaushik, Hovy, and Lipton]{kaushik2020cad}
Divyansh Kaushik, Eduard Hovy, and Zachary~C. Lipton.
\newblock \href{https://arxiv.org/abs/1909.12434}{Learning the difference that
  makes a difference with counterfactually-augmented data}.
\newblock In \emph{International Conference on Learning Representations
  (ICLR)}, 2020.
\newblock arXiv:1909.12434.

\bibitem[Kim et~al.(2024)Kim, Moon, Tabrizi, Lee, Mahoney, Keutzer, and
  Gholami]{kim2024llmcompiler}
Sehoon Kim, Suhong Moon, Ryan Tabrizi, et~al.
\newblock \href{https://arxiv.org/abs/2312.04511}{An {LLM} compiler for
  parallel function calling}.
\newblock In \emph{Proceedings of the 41st International Conference on Machine
  Learning (ICML)}, 2024.
\newblock arXiv:2312.04511.

\bibitem[Ko et~al.(2017)Ko, Peddinti, Povey, Seltzer, and Khudanpur]{ko2017rir}
Tom Ko, Vijayaditya Peddinti, Daniel Povey, Michael~L. Seltzer, and Sanjeev
  Khudanpur.
\newblock \href{https://doi.org/10.1109/ICASSP.2017.7953152}{A study on data
  augmentation of reverberant speech for robust speech recognition}.
\newblock In \emph{IEEE International Conference on Acoustics, Speech and
  Signal Processing (ICASSP)}, pages 5220--5224, 2017.

\bibitem[Kwon et~al.(2023)Kwon, Li, Zhuang, Sheng, Zheng, Yu, Gonzalez, Zhang,
  and Stoica]{kwon2023vllm}
Woosuk Kwon, Zhuohan Li, Siyuan Zhuang, et~al.
\newblock \href{https://arxiv.org/abs/2309.06180}{Efficient memory management
  for large language model serving with {PagedAttention}}.
\newblock In \emph{Proceedings of the 29th Symposium on Operating Systems
  Principles (SOSP)}, pages 611--626, 2023.
\newblock arXiv:2309.06180.

\bibitem[Lee et~al.(2024)Lee, Park, Kim, and Seo]{lee2024janus}
Seongyun Lee, Sue~Hyun Park, Seungone Kim, and Minjoon Seo.
\newblock \href{https://arxiv.org/abs/2405.17977}{Aligning to thousands of
  preferences via system message generalization}.
\newblock In \emph{Advances in Neural Information Processing Systems
  (NeurIPS)}, volume~37, 2024.
\newblock arXiv:2405.17977.

\bibitem[Li et~al.(2025)Li, Guo, Yao, Liu, and Wang]{li2025homebench}
Silin Li, Yuhang Guo, Jiashu Yao, Zeming Liu, and Haifeng Wang.
\newblock \href{https://arxiv.org/abs/2505.19628}{{HomeBench}: Evaluating
  {LLMs} in smart homes with valid and invalid instructions across single and
  multiple devices}.
\newblock In \emph{Proceedings of the 63rd Annual Meeting of the Association
  for Computational Linguistics (ACL)}, 2025.
\newblock arXiv:2505.19628.

\bibitem[Lin et~al.(2025)Lin, Wen, Peng, Nie, Liao, Wang, Mo, Zhou, Cheng,
  Zhao, Wang, and Zhang]{lin2025hammer}
Qiqiang Lin, Muning Wen, Qiuying Peng, et~al.
\newblock \href{https://openreview.net/forum?id=yVQcr4qjD6}{Hammer: Robust
  function-calling for on-device language models via function masking}.
\newblock In \emph{International Conference on Learning Representations
  (ICLR)}, 2025.
\newblock arXiv:2410.04587.

\bibitem[Liu et~al.(2025)Liu, Huang, Zeng, Hao, Yu, Li, Wang, Gan, Liu, Yu,
  Wang, Wang, Ning, Hou, Wang, Wu, Wang, Liu, Wang, Tang, Tu, Shang, Jiang,
  Tang, Lian, Liu, and Chen]{liu2025toolace}
Weiwen Liu, Xu~Huang, Xingshan Zeng, et~al.
\newblock \href{https://arxiv.org/abs/2409.00920}{{ToolACE}: Winning the points
  of {LLM} function calling}.
\newblock In \emph{International Conference on Learning Representations
  (ICLR)}, 2025.
\newblock arXiv:2409.00920.

\bibitem[Liu et~al.(2026)Liu, Tan, Wang, and Guo]{liu2026actionspace}
Yinhong Liu, Zhili Tan, Zilin Wang, and Zhijiang Guo.
\newblock \href{https://arxiv.org/abs/2609.34971}{Action-space shaping for
  {LLM} agents: Measuring and mitigating tool-schema bias}.
\newblock \emph{arXiv preprint arXiv:2609.34971}, 2026.

\bibitem[Liu et~al.(2024)Liu, Hoang, Zhang, Zhu, Lan, Kokane, Tan, Yao, Liu,
  Feng, Murthy, Yang, Savarese, Niebles, Wang, Heinecke, and
  Xiong]{liu2024apigen}
Zuxin Liu, Thai Hoang, Jianguo Zhang, et~al.
\newblock \href{https://arxiv.org/abs/2406.18518}{{APIGen}: Automated pipeline
  for generating verifiable and diverse function-calling datasets}.
\newblock In \emph{Advances in Neural Information Processing Systems
  (NeurIPS)}, volume~37, 2024.
\newblock arXiv:2406.18518.

\bibitem[Mauch and Dixon(2014)]{mauch2014pyin}
Matthias Mauch and Simon Dixon.
\newblock \href{https://doi.org/10.1109/ICASSP.2014.6853678}{{pYIN}: A
  fundamental frequency estimator using probabilistic threshold distributions}.
\newblock In \emph{IEEE International Conference on Acoustics, Speech and
  Signal Processing (ICASSP)}, pages 659--663, 2014.

\bibitem[Pahwa et~al.(2026)Pahwa, Beedu, Priye, Gandhi, Takawale, Baijal, and
  Yang]{pahwa2026audio2tool}
Ramit Pahwa, Apoorva Beedu, Parivesh Priye, et~al.
\newblock \href{https://arxiv.org/abs/2604.22821}{{Audio2Tool}: Speak, call,
  act -- a dataset for benchmarking speech tool use}.
\newblock \emph{arXiv preprint arXiv:2604.22821}, 2026.

\bibitem[Patil et~al.(2024)Patil, Zhang, Wang, and Gonzalez]{patil2024gorilla}
Shishir~G. Patil, Tianjun Zhang, Xin Wang, and Joseph~E. Gonzalez.
\newblock \href{https://arxiv.org/abs/2305.15334}{Gorilla: Large language model
  connected with massive {APIs}}.
\newblock In \emph{Advances in Neural Information Processing Systems
  (NeurIPS)}, volume~37, 2024.
\newblock arXiv:2305.15334.

\bibitem[Patil et~al.(2025)Patil, Mao, Yan, Ji, Suresh, Stoica, and
  Gonzalez]{patil2025bfcl}
Shishir~G. Patil, Huanzhi Mao, Fanjia Yan, et~al.
\newblock \href{https://proceedings.mlr.press/v267/patil25a.html}{The berkeley
  function calling leaderboard ({BFCL}): From tool use to agentic evaluation of
  large language models}.
\newblock In \emph{Proceedings of the 42nd International Conference on Machine
  Learning (ICML)}, volume 267 of \emph{Proceedings of Machine Learning
  Research}, pages 48371--48392. PMLR, 2025.

\bibitem[Peng et~al.(2026)Peng, Liu, Gao, Gao, Chen, Li, and Chen]{peng2026spokenfc}
Yuezhang Peng, Yuxin Liu, Changfeng Gao, et~al.
\newblock \href{https://arxiv.org/abs/2608.05126}{Spoken function calling: A new perspective on spoken language understanding for large audio language models}.
\newblock \emph{arXiv preprint arXiv:2608.05126}, 2026.

\bibitem[Porter and {Home Assistant Contributors}(2025)]{porter2025hadatasets}
Allen Porter and {Home Assistant Contributors}.
\newblock Home assistant datasets and {Home LLM} leaderboard.
\newblock \url{https://github.com/allenporter/home-assistant-datasets}, 2025.

\bibitem[Prabhakar et~al.(2025)Prabhakar, Liu, Zhu, Zhang, Awalgaonkar, Wang,
  Liu, Chen, Hoang, Niebles, Heinecke, Yao, Wang, Savarese, and
  Xiong]{prabhakar2025apigenmt}
Akshara Prabhakar, Zuxin Liu, Ming Zhu, et~al.
\newblock \href{https://arxiv.org/abs/2504.03601}{{APIGen-MT}: Agentic pipeline
  for multi-turn data generation via simulated agent-human interplay}.
\newblock \emph{arXiv preprint arXiv:2504.03601}, 2025.

\bibitem[Qin et~al.(2024)Qin, Liang, Ye, Zhu, Yan, Lu, Lin, Cong, Tang, Qian,
  Zhao, Hong, Tian, Xie, Zhou, Gerstein, Li, Liu, and Sun]{qin2024toolllm}
Yujia Qin, Shihao Liang, Yining Ye, et~al.
\newblock \href{https://arxiv.org/abs/2307.16789}{{ToolLLM}: Facilitating large
  language models to master 16000+ real-world {APIs}}.
\newblock In \emph{International Conference on Learning Representations
  (ICLR)}, 2024.
\newblock arXiv:2307.16789.

\bibitem[Qu et~al.(2025)Qu, Dai, Wei, Cai, Wang, Yin, Xu, and Wen]{qu2025draft}
Changle Qu, Sunhao Dai, Xiaochi Wei, et~al.
\newblock \href{https://arxiv.org/abs/2410.08197}{From exploration to mastery:
  Enabling {LLMs} to master tools via self-driven interactions}.
\newblock In \emph{International Conference on Learning Representations
  (ICLR)}, 2025.
\newblock arXiv:2410.08197.

\bibitem[Ray et~al.(2026)Ray, Dhandhania, Barres, and Narasimhan]{ray2026tauvoice}
Soham Ray, Keshav Dhandhania, Victor Barres, and Karthik Narasimhan.
\newblock \href{https://arxiv.org/abs/2603.13686}{$\tau$-Voice: Benchmarking full-duplex voice agents on real-world domains}.
\newblock \emph{arXiv preprint arXiv:2603.13686}, 2026.

\bibitem[Ross et~al.(2025)Ross, Mahabaleshwarkar, and Suhara]{ross2025when2call}
Hayley Ross, Ameya Sunil Mahabaleshwarkar, and Yoshi Suhara.
\newblock \href{https://aclanthology.org/2025.naacl-long.174/}{{When2Call}: When (not) to call tools}.
\newblock In \emph{Proceedings of NAACL 2025 (Volume 1: Long Papers)}, pages 3391--3409, 2025.

\bibitem[Schick et~al.(2023)Schick, Dwivedi-Yu, Dess{\`\i}, Raileanu, Lomeli,
  Hambro, Zettlemoyer, Cancedda, and Scialom]{schick2023toolformer}
Timo Schick, Jane Dwivedi-Yu, Roberto Dess{\`\i}, et~al.
\newblock
  \href{https://proceedings.neurips.cc/paper_files/paper/2023/hash/d842425e4bf79ba039352da0f658a906-Abstract-Conference.html}{Toolformer:
  Language models can teach themselves to use tools}.
\newblock In \emph{Advances in Neural Information Processing Systems
  (NeurIPS)}, volume~36, pages 68539--68551, 2023.
\newblock arXiv:2302.04761.

\bibitem[Shoeybi et~al.(2019)Shoeybi, Patwary, Puri, LeGresley, Casper, and
  Catanzaro]{shoeybi2019megatron}
Mohammad Shoeybi, Mostofa Patwary, Raul Puri, Patrick LeGresley, Jared Casper,
  and Bryan Catanzaro.
\newblock \href{https://arxiv.org/abs/1909.08053}{{Megatron-LM}: Training
  multi-billion parameter language models using model parallelism}.
\newblock \emph{arXiv preprint arXiv:1909.08053}, 2019.

\bibitem[Song et~al.(2026)Song, Chang, Dong, Zhu, Wen, and Dou]{song2026envscaler}
Xiaoshuai Song, Haofei Chang, Guanting Dong, et~al.
\newblock \href{https://arxiv.org/abs/2601.05808}{{EnvScaler}: Scaling tool-interactive environments for {LLM} agent via programmatic synthesis}.
\newblock \emph{arXiv preprint arXiv:2601.05808}, 2026.

\bibitem[Sun et~al.(2018)Sun, Yeh, Ostendorf, Hwang, and Xie]{sun2018aurora}
Sining Sun, Ching-Feng Yeh, Mari Ostendorf, Mei-Yuh Hwang, and Lei Xie.
\newblock \href{https://doi.org/10.21437/Interspeech.2018-1247}{Training
  augmentation with adversarial examples for robust speech recognition}.
\newblock In \emph{Interspeech}, pages 2404--2408, 2018.

\bibitem[Tang et~al.(2024)Tang, Yu, Sun, Chen, Tan, Li, Lu, Ma, and
  Zhang]{tang2024salmonn}
Changli Tang, Wenyi Yu, Guangzhi Sun, et~al.
\newblock \href{https://arxiv.org/abs/2310.13289}{{SALMONN}: Towards generic
  hearing abilities for large language models}.
\newblock In \emph{International Conference on Learning Representations
  (ICLR)}, 2024.
\newblock arXiv:2310.13289.

\bibitem[Wallace et~al.(2024)Wallace, Xiao, Leike, Weng, Heidecke, and
  Beutel]{wallace2024hierarchy}
Eric Wallace, Kai Xiao, Reimar Leike, Lilian Weng, Johannes Heidecke, and Alex
  Beutel.
\newblock \href{https://arxiv.org/abs/2404.13208}{The instruction hierarchy:
  Training {LLMs} to prioritize privileged instructions}.
\newblock \emph{arXiv preprint arXiv:2404.13208}, 2024.

\bibitem[Wang et~al.(2023)Wang, Chen, Wu, Zhang, Zhou, Liu, Chen, Liu, Wang,
  Li, He, Zhao, and Wei]{wang2023valle}
Chengyi Wang, Sanyuan Chen, Yu~Wu, et~al.
\newblock \href{https://arxiv.org/abs/2301.02111}{Neural codec language models
  are zero-shot text to speech synthesizers}.
\newblock \emph{arXiv preprint arXiv:2301.02111}, 2023.

\bibitem[Wang et~al.(2024)Wang, Li, Fu, Zhang, Shen, Xie, Li, Sun, and
  Ma]{wang2024freezeomni}
Xiong Wang, Yangze Li, Chaoyou Fu, et~al.
\newblock \href{https://arxiv.org/abs/2411.00774}{{Freeze-Omni}: A smart and
  low latency speech-to-speech dialogue model with frozen {LLM}}.
\newblock \emph{arXiv preprint arXiv:2411.00774}, 2024.

\bibitem[Wen et~al.(2026)Wen, Song, and Chen]{wen2026propensity}
Jiaxin Wen, Dawn Song, and Lijie Chen.
\newblock Generalization science {I}: Reward hacking propensity.
\newblock
  \url{https://jiaxin-wen.github.io/blog/reward-hacking-propensity.html}, 2026.

\bibitem[Westhausen and Meyer(2020)]{westhausen2020dtln}
Nils~L. Westhausen and Bernd~T. Meyer.
\newblock \href{https://doi.org/10.21437/Interspeech.2020-2631}{Dual-signal
  transformation {LSTM} network for real-time noise suppression}.
\newblock In \emph{Interspeech}, pages 2477--2481, 2020.

\bibitem[Xie and Wu(2024)]{xie2024miniomni}
Zhifei Xie and Changqiao Wu.
\newblock \href{https://arxiv.org/abs/2408.16725}{{Mini-Omni}: Language models
  can hear, talk while thinking in streaming}.
\newblock \emph{arXiv preprint arXiv:2408.16725}, 2024.

\bibitem[Xu et~al.(2025{\natexlab{a}})Xu, Guo, He, Hu, He, Bai, Chen, Wang,
  Fan, Dang, Zhang, Wang, Chu, and Lin]{xu2025qwen25omni}
Jin Xu, Zhifang Guo, Jinzheng He, et~al.
\newblock \href{https://arxiv.org/abs/2503.20215}{{Qwen2.5-Omni Technical
  Report}}.
\newblock \emph{arXiv preprint arXiv:2503.20215}, 2025{\natexlab{a}}.

\bibitem[Xu et~al.(2025{\natexlab{b}})Xu, Guo, Hu, Chu, Wang, He, Wang, Shi,
  He, Zhu, Lv, Wang, Guo, Wang, Ma, Zhang, Zhang, Hao, Guo, Yang, Zhang, Ma,
  Wei, Bai, Chen, Liu, Wang, Yang, Liu, Ren, Zheng, Men, Zhou, Yu, Yang, Yu,
  Zhou, and Lin]{xu2025omni}
Jin Xu, Zhifang Guo, Hangrui Hu, et~al.
\newblock \href{https://arxiv.org/abs/2509.17765}{{Qwen3-Omni Technical
  Report}}.
\newblock \emph{arXiv preprint arXiv:2509.17765}, 2025{\natexlab{b}}.

\bibitem[Xu et~al.(2025{\natexlab{c}})Xu, Meza~Soria, Tan, Roy, Agrawal,
  Poovendran, and Panda]{xu2025toucan}
Zhangchen Xu, Adriana Meza~Soria, Shawn Tan, et~al.
\newblock \href{https://arxiv.org/abs/2510.01179}{{TOUCAN}: Synthesizing 1.5m
  tool-agentic data from real-world {MCP} environments}.
\newblock \emph{arXiv preprint arXiv:2510.01179}, 2025{\natexlab{c}}.

\bibitem[Yao et~al.(2023)Yao, Zhao, Yu, Du, Shafran, Narasimhan, and
  Cao]{yao2023react}
Shunyu Yao, Jeffrey Zhao, Dian Yu, et~al.
\newblock \href{https://arxiv.org/abs/2210.03629}{{ReAct}: Synergizing
  reasoning and acting in language models}.
\newblock In \emph{International Conference on Learning Representations
  (ICLR)}, 2023.
\newblock arXiv:2210.03629.

\bibitem[Yin et~al.(2025)Yin, Wang, Hsu, Yan, Jiang, Chen, Gu, Le, Chang, Lee,
  Palangi, and Pfister]{yin2025magnet}
Fan Yin, Zifeng Wang, I-Hung Hsu, et~al.
\newblock \href{https://arxiv.org/abs/2503.07826}{Magnet: Multi-turn tool-use
  data synthesis and distillation via graph translation}.
\newblock In \emph{Proceedings of the 63rd Annual Meeting of the Association
  for Computational Linguistics (ACL)}, 2025.
\newblock arXiv:2503.07826.

\bibitem[Yuan et~al.(2024)Yuan, Song, Chen, Tan, Shen, Ren, Li, and
  Yang]{yuan2024easytool}
Siyu Yuan, Kaitao Song, Jiangjie Chen, et~al.
\newblock \href{https://arxiv.org/abs/2401.06201}{{EASYTOOL}: Enhancing
  {LLM}-based agents with concise tool instruction}.
\newblock \emph{arXiv preprint arXiv:2401.06201}, 2024.

\bibitem[Zeng et~al.(2024)Zeng, Du, Liu, Wang, Jiang, Zhao, Dong, and
  Tang]{zeng2024glm4voice}
Aohan Zeng, Zhengxiao Du, Mingdao Liu, et~al.
\newblock \href{https://arxiv.org/abs/2412.02612}{{GLM-4-Voice}: Towards
  intelligent and human-like end-to-end spoken chatbot}.
\newblock \emph{arXiv preprint arXiv:2412.02612}, 2024.

\bibitem[Zhang et~al.(2023)Zhang, Li, Zhang, Zhan, Wang, Zhou, and
  Qiu]{zhang2023speechgpt}
Dong Zhang, Shimin Li, Xin Zhang, et~al.
\newblock \href{https://arxiv.org/abs/2305.11000}{{SpeechGPT}: Empowering large
  language models with intrinsic cross-modal conversational abilities}.
\newblock \emph{arXiv preprint arXiv:2305.11000}, 2023.

\bibitem[Zhang et~al.(2025)Zhang, Yu, Fu, Huang, and Li]{zhang2025iopo}
Xinghua Zhang, Haiyang Yu, Cheng Fu, Fei Huang, and Yongbin Li.
\newblock \href{https://arxiv.org/abs/2411.06208}{{IOPO}: Empowering {LLMs}
  with complex instruction following via input-output preference optimization}.
\newblock In \emph{Proceedings of the 63rd Annual Meeting of the Association
  for Computational Linguistics (ACL)}, 2025.
\newblock arXiv:2411.06208.

\bibitem[Zhao et~al.(2024)Zhao, Huang, Hu, Wang, Mao, Zhang, Zhang, Jiang, Wu,
  Ai, Wang, Zhou, and Chen]{zhao2024swift}
Yuze Zhao, Jintao Huang, Jinghan Hu, et~al.
\newblock \href{https://arxiv.org/abs/2408.05517}{{SWIFT}: A scalable
  lightweight infrastructure for fine-tuning}.
\newblock \emph{arXiv preprint arXiv:2408.05517}, 2024.

\bibitem[Zheng et~al.(2023)Zheng, Cheng, Chen, Wang, and
  Chen]{zheng20233dspeaker}
Siqi Zheng, Luyao Cheng, Yafeng Chen, Hui Wang, and Qian Chen.
\newblock \href{https://arxiv.org/abs/2306.15354}{{3D-Speaker: A Large-Scale
  Multi-Device, Multi-Distance, and Multi-Dialect Corpus for Speech
  Representation Disentanglement}}.
\newblock \emph{arXiv preprint arXiv:2306.15354}, 2023.

\bibitem[Zhou et~al.(2023)Zhou, Lu, Mishra, Brahma, Basu, Luan, Zhou, and
  Hou]{zhou2023ifeval}
Jeffrey Zhou, Tianjian Lu, Swaroop Mishra, et~al.
\newblock \href{https://arxiv.org/abs/2311.07911}{Instruction-following
  evaluation for large language models}.
\newblock \emph{arXiv preprint arXiv:2311.07911}, 2023.

\bibitem[Zhou et~al.(2026)Zhou, Zeng, Liu, Li, Yu, Gui, Wu, Wang, Shen, Ye,
  Zhang, Zhou, Bai, Sun, Deng, Shi, Wu, and Liu]{zhou2026voxcpm2}
Yixuan Zhou, Guoyang Zeng, Xin Liu, et~al.
\newblock \href{https://arxiv.org/abs/2606.06928}{{VoxCPM2 Technical Report}}.
\newblock \emph{arXiv preprint arXiv:2606.06928}, 2026.

\end{thebibliography}
